\documentclass[runningheads]{llncs}

\usepackage[T1]{fontenc}
\usepackage{amsmath}
\usepackage{newtxtext}
\usepackage[varvw]{newtxmath}
\usepackage{graphicx}
\usepackage{adjustbox}
\usepackage{mathrsfs}
\usepackage[title]{appendix}
\usepackage{xcolor}
\usepackage{booktabs}
\usepackage{placeins}
\usepackage{algorithm}
\usepackage{algpseudocode}
\usepackage{tikz}
\usepackage[hidelinks]{hyperref}
\begin{document}

\title{FusedSpaceFed: Enhanced Federated Learning Through Dual-Space Data Fusion}
\titlerunning{FusedSpaceFed}
\author{Antonio Di Cecco\inst{1} \and
Carlo Metta\inst{2}\thanks{Corresponding author.} \and
Luigi Amedeo Bianchi\inst{3} \and
Michelangelo Vegli\`o\inst{1} \and
Maurizio Parton\inst{1}}
\authorrunning{A. Di Cecco et al.}
\institute{University of Chieti-Pescara, Pescara, Italy\\
\email{antonio.dicecco@unicampus.it}\\
\email{michelangelo.veglio@unicampus.it}\\
\email{maurizio.parton@unich.it}
\and ISTI-CNR, Pisa, Italy\\
\email{carlo.metta@isti.cnr.it}
\and University of Trento, Trento, Italy\\
\email{luigiamedeo.bianchi@unitn.it}}
\maketitle
\begin{abstract}
FusedSpaceFed addresses heterogeneous client data in federated image classification. Each client retains a private multiscale encoder and uses a shared decoder to add a learned correction to the original input. Local training alternates an encoder-only reconstruction warm-up with end-to-end classification. At a fixed model state, we express the change in classifier-gradient dispersion as the sum of an added variance and a covariance term. We test the method on twelve MedMNIST datasets, natural writer-level FEMNIST, and five-domain Digits. FusedSpaceFed achieves its clearest accuracy gains under severe label skew and improves over a FedAvg variant matched for active parameters and counted training FLOPs on Digits. Gradient probes show that absolute dispersion can decrease with little change in normalized dispersion or directional agreement.
\end{abstract}

\section{Introduction}

Federated Learning (FL) enables multiple clients to train a shared model
while retaining their private data~\cite{mcmahan2017communication,kairouz2021advances}.
Client data can differ substantially, and local steps on heterogeneous
objectives can move client models in different directions. Analyses of
local and distributed SGD relate this behavior to heterogeneity in the
local gradients~\cite{stich2019localsgd,woodworth2020minibatch}.

Traditional approaches mitigate this problem through proximal regularization, control variates, gradient tracking, or personalized model components~\cite{li2018federated,karimireddy2020scaffold,haddadpour2021compression,arivazhagan2019fedper,collins2021fedrep,li2021ditto,li2021fedbn}.
FusedSpaceFed changes the representation supplied to the classifier.
Each client adds a learned, client-conditioned signal from a private
encoder and a shared decoder to its original input. We study how this
changes predictive performance and absolute classifier-gradient dispersion.

Medical imaging provides two distinct sources of heterogeneity.
Hospitals can differ in disease prevalence, in their patient populations,
and in their acquisition processes~\cite{sheller2018multi,guan2024federated}.
Scanner settings, reconstruction pipelines and calibration can alter
intensity, contrast and noise even for the same
pathology~\cite{glocker2019machine,dinsdale2021unlearning}. Different
observations can therefore change the local objective and its gradient.

We test these aspects separately. MedMNIST isolates label skew by
varying class proportions across clients. The five-domain Digits
benchmark tests feature heterogeneity, and FEMNIST tests natural
writer-level heterogeneity. FusedSpaceFed retains a private
multiscale encoder $E_i$ and shares a decoder $D$ and classifier.
It uses $x+r_i(x)$ for classification, with $r_i(x)=D(E_i(x))$.

The contributions of this work are:
\begin{itemize}
    \item an asymmetric federated architecture composed of private multiscale encoders, a shared decoder and a shared classifier;
    \item a two-phase local optimization protocol that alternates an encoder-only reconstruction warm-up with classification-only end-to-end training of the encoder, decoder, and classifier;
\item an exact fixed-round decomposition of classifier-gradient dispersion,
      with a diagnostic for when the covariance offsets the added variance;
\item an empirical evaluation on twelve MedMNIST datasets, two-class
      partitions, a Dirichlet stress test, writer-level FEMNIST and
      five-domain Digits, including component ablations and a controlled
      study of label skew.
\end{itemize}

The method combines a private multiscale encoder, a federated decoder,
additive input-space fusion and per-round two-phase optimization.
The private encoder produces client-specific features. The shared
decoder maps those features to a task-dependent correction in input
space.

\section{Background and Related Work}\label{sec:background}

Federated learning is affected by both statistical heterogeneity and partial client participation. FedAvg performs repeated local optimization followed by server-side parameter averaging~\cite{mcmahan2017communication}. FedProx adds a proximal penalty that limits the distance between local and global parameters~\cite{li2018federated}, while SCAFFOLD uses client and server control variates to correct local update drift~\cite{karimireddy2020scaffold}. FedDyn introduces a dynamic regularizer, MOON aligns local and global representations through contrastive learning, and FedNTD preserves global knowledge by distilling predictions associated with non-ground-truth classes~\cite{acar2021feddyn,li2021moon,lee2022preservation}.

FedVG uses gradients on a server-held validation set to guide client
aggregation \cite{devkota2026fedvg}. FusedSpaceFed applies uniform
aggregation and changes the classifier input on the client. The
server does not require validation data for aggregation.

Personalized FL separates shared and private components. FedPer keeps
personalization layers local~\cite{arivazhagan2019fedper}. FedRep shares
a representation and trains client-specific prediction
heads~\cite{collins2021fedrep}, while Ditto regularizes local
models against a global model~\cite{li2021ditto}. FedBN keeps BatchNorm
local to address feature shift~\cite{li2021fedbn}. LG-Fed and FedGH use
client-specific feature extractors with a shared prediction
component~\cite{liang2020lgfed,yi2023fedgh}.

HarmoFL harmonizes frequency amplitudes and uses local weight
perturbations for heterogeneous medical imaging~\cite{jiang2022harmofl}.
Specificity-preserving FL retains site-specific information for MR
reconstruction~\cite{feng2023specificity}. FusedSpaceFed focuses on
classification. Its private multiscale encoder and shared decoder
produce a correction in input space, which is added to the original
image. Its end-to-end objective is the classification loss.

Generative federated methods use learned models to exchange
information through sample synthesis or distributed generative
components~\cite{tu2021fedcvae,qu2022sdafl,zhang2024fissionvae}.
FusedSpaceFed keeps the encoder--decoder pathway active on the client
during both training and inference.

\paragraph{Architectural design.}
Outside FL, GloNets expose multiple representation levels to the prediction head~\cite{dicecco2024glonets}, and SwitchPath uses stochastic activations to enhance exploration~\cite{dicecco2025switchpath,dicecco2025switchpathds}. We instead retain a direct input path alongside a client-conditioned correction.

\subsection{Federated objective and gradient dispersion}

Let $\theta$ denote the parameters of a shared classifier and let
$\mathcal{S}_t$ be the set of clients participating at communication round~$t$,
with $m_t=|\mathcal{S}_t|$. For a scalar task loss $\ell_{\mathrm{task}}$, the
local objective of client~$i$ is
\begin{equation*}
F_i^{\mathrm{orig}}(\theta)
=
\mathbb{E}_{(x,y)\sim\mathcal{D}_i}
\left[
\ell_{\mathrm{task}}\!\left(\mathcal{C}_{\theta}(x),y\right)
\right].
\end{equation*}
Within each dispersion measurement, the shared classifier is fixed
at a common parameter vector. For the original inputs at $\theta_t$,
define
\begin{align*}
g_{i,t} &:= \nabla_{\theta}F_i^{\mathrm{orig}}(\theta_t),\\
\bar{g}_t &:= \frac{1}{m_t}\sum_{i\in\mathcal{S}_t}g_{i,t}.
\end{align*}
The corresponding gradient dissimilarity is
\begin{equation}
\label{eq:gradient_dissimilarity}
\Gamma_t
=
\frac{1}{m_t}
\sum_{i\in\mathcal{S}_t}
\left\|g_{i,t}-\bar{g}_t\right\|_2^2.
\end{equation}
The statistic measures the absolute spread of the client gradients.
Positive rescaling changes this spread even when the directions
remain the same. Section~\ref{sec:theory} uses the same statistic
to compare original and fused inputs at a fixed state. Realized
client updates after several local steps also depend on the update
rule and the local trajectory.

\section{Methodology}\label{sec:method}

We describe FusedSpaceFed for medical images. A private encoder and
a shared decoder produce a client-conditioned signal $r_i(x)$, which
is added to the original image before classification.
Algorithm~\ref{alg:fusedspacefed} summarizes training.

\subsection{Dual-Space Architecture}

Client $i\in\{1,\ldots,K\}$ holds
$\mathcal{D}_i=\{(x_j^{(i)},y_j^{(i)})\}_{j=1}^{n_i}$, where $n_i$
is the number of local examples. Inputs have shape
$c_{\mathrm{in}}\times H\times W$. The two pooling stages require
$H$ and $W$ to be multiples of four.

\paragraph{Private multiscale encoder.}
Client~$i$ maintains a private convolutional encoder $E_i$. Because the
implementation uses a compact U-Net with skip connections~\cite{ronneberger2015unet}, the encoder output
is a tuple of multiscale feature maps rather than a single latent vector:
\begin{equation*}
E_i(x)
=
h_i(x)
=
\left(s_i^{(1)}(x),s_i^{(2)}(x),z_i(x)\right),
\end{equation*}
where $s_i^{(1)}(x)\in\mathbb{R}^{16\times H\times W}$ and
$s_i^{(2)}(x)\in\mathbb{R}^{32\times(H/2)\times(W/2)}$ are the
skip tensors in the reference implementation. The bottleneck
$z_i(x)\in\mathbb{R}^{d_z\times(H/4)\times(W/4)}$ has $d_z$
channels. The shared decoder receives client-specific skip tensors.
The local losses impose no explicit cross-client channel-alignment term.

\paragraph{Shared decoder.}
The decoder $D$ receives the complete multiscale representation:
\begin{equation*}
r_i(x)
=
D\!\left(h_i(x)\right)
=
D\!\left(s_i^{(1)}(x),s_i^{(2)}(x),z_i(x)\right).
\end{equation*}
The decoder maps its output to the input shape and ends in a linear
convolution. Its local copies are initialized from the shared decoder
at the start of each round.

\paragraph{Shared classifier and fusion.}
The classifier $\mathcal{C}$ maps the fused image to
$c_{\mathrm{out}}$ logits. The medical and writer-level experiments
use ResNet20-v2~\cite{he2016identity}. The Digits backbone is described
in Appendix~\ref{app:capacity_compute_comparison}.
\begin{equation*}
x_{\mathrm{fused}}^{(i)}
=
x+r_i(x),\qquad
o_i
=
\mathcal{C}\!\left(x_{\mathrm{fused}}^{(i)}\right)
\in\mathbb{R}^{c_{\mathrm{out}}}.
\end{equation*}
For multiclass datasets, $c_{\mathrm{out}}$ is the number of mutually
exclusive classes. For ChestMNIST, it is the number of independently predicted
labels. Additive fusion preserves the spatial dimensions and number of channels
of the original input.

The sum is passed to the classifier without clipping or additional
normalization. In the Digits experiments, inputs are normalized to
$[-1,1]$ and the decoder and fused outputs may leave this interval.
Figure~\ref{fig:digits_decoder_probe} clips values for display only.
Appendix~\ref{app:repro_details} gives the reference layer specification
and parameter counts.

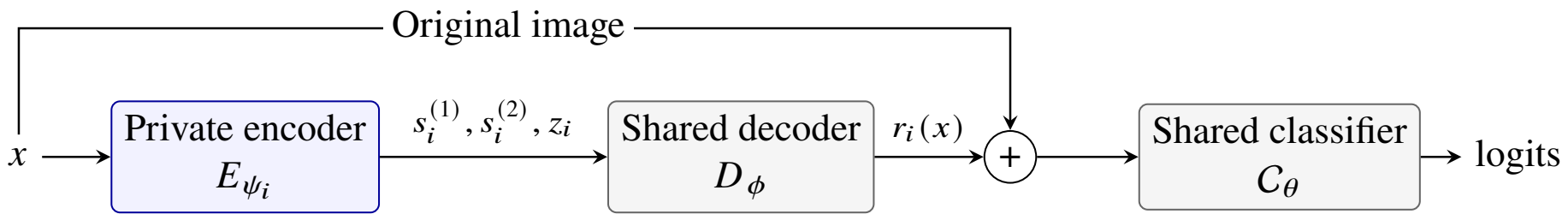
\begin{figure}[tb]
\centering
\resizebox{\linewidth}{!}{%
\begin{tikzpicture}[x=1cm,y=1cm,font=\small,>=stealth,
    module/.style={draw,rounded corners=2pt,minimum width=1.9cm,minimum height=.76cm,align=center,inner sep=3pt},
    signal/.style={draw,->,line width=.5pt}]
\node (x) at (0,0) {$x$};
\node[module,draw=blue!60!black,fill=blue!5] (e) at (1.85,0) {Private encoder\\$E_{\psi_i}$};
\node[module,draw=black!60,fill=black!4] (d) at (5.90,0) {Shared decoder\\$D_\phi$};
\node[draw,circle,inner sep=1.7pt] (sum) at (8.10,0) {$+$};
\node[module,draw=black!60,fill=black!4] (c) at (10.30,0) {Shared classifier\\$\mathcal C_\theta$};
\node (o) at (12.25,0) {logits};
\draw[signal] (x) -- (e);
\draw[signal] (e) -- node[midway,above,font=\scriptsize] {$s_i^{(1)},s_i^{(2)},z_i$} (d);
\draw[signal] (d) -- node[midway,above,font=\scriptsize] {$r_i(x)$} (sum);
\draw[signal] (sum) -- (c);
\draw[signal] (c) -- (o);
\draw[signal] (x.north) -- (0,1.05) -| (sum.north);
\node[fill=white,inner sep=2pt] at (4.0,1.05) {Original image};
\end{tikzpicture}}
\caption{The classifier receives the sum of the original image and the decoded correction. The server aggregates the decoder and classifier. Each client stores its own encoder.}
\label{fig:architecture}
\end{figure}

Figure~\ref{fig:architecture} shows the two input paths and the boundary
between private and shared model state.

\subsection{Training Objectives}\label{sec:training_obj}

Local optimization consists of two consecutive phases in every communication
round. The two losses are not combined into a weighted joint objective.

\paragraph{Phase 1: encoder reconstruction warm-up.}
At the beginning of round~$t$, client~$i$ receives the shared decoder
$D_{\phi_t}$ and classifier $\mathcal{C}_{\theta_t}$. The decoder parameters
are frozen and the classifier is outside the reconstruction computation.
Starting from the stored $\psi_{i,t}$, client~$i$ updates only its encoder
for $E_w$ epochs under the following objective:

\begin{equation*}
\mathcal{L}_{\mathrm{rec}}^{(i)}
=
\mathbb{E}_{x\sim\mathcal{D}_i}
\left[
\frac{\left\|x-D_{\phi_t}\!\left(E_{\psi_i}(x)\right)\right\|_2^2}
{c_{\mathrm{in}}HW}
\right].
\end{equation*}
The resulting encoder state is denoted by $\psi_{i,t}^{\mathrm{warm}}$.

\paragraph{Phase 2: end-to-end classification.}
The second phase initializes local parameters at
$(\psi_{i,t}^{\mathrm{warm}},\phi_t,\theta_t)$ and updates all three
modules for $E$ local epochs using only
\begin{equation*}
\mathcal{L}_{\mathrm{cls}}^{(i)}
=
\mathbb{E}_{(x,y)\sim\mathcal{D}_i}
\left[
\ell_{\mathrm{task}}
\left(
\mathcal{C}_{\theta_i}
\left(
x+D_{\phi_i}\!\left(E_{\psi_i}(x)\right)
\right),
y
\right)
\right].
\end{equation*}
No pixel-level reconstruction term is included in Phase~2. Gradients of
$\mathcal{L}_{\mathrm{cls}}^{(i)}$ propagate through the fused input and update
the classifier, decoder, and private encoder.
For the multiclass MedMNIST tasks and FEMNIST,
$\ell_{\mathrm{task}}$ is the softmax cross-entropy loss. ChestMNIST is a
multi-label task and uses binary cross-entropy with logits for each label.
The reconstruction loss in Phase~1 is mean squared error for every dataset.

The decoder is trained by the Phase~2 task loss. Its output serves as
a client-conditioned correction for classification. An exact identity
output $r_i(x)=x$ would produce $2x$, whereas the task loss can learn a
different correction. In local replays from the round-300 Digits
checkpoints, mean reconstruction MSE is 0.4512 before warm-up, 0.4477
after warm-up and 0.5028 after the classification epoch
(Appendix~\ref{app:digits_decoder}).

\subsection{Global Aggregation}\label{sec:aggregation}

Let $\mathcal{S}_t$ denote the active clients at round~$t$ and
$m_t=|\mathcal{S}_t|$. After local training, every active client sends its
updated decoder parameters $\phi_i^{t+1}$ and classifier parameters
$\theta_i^{t+1}$ to the server. FusedSpaceFed uses uniform client averaging:
\begin{align}
\phi_{t+1}
&=
\frac{1}{m_t}
\sum_{i\in\mathcal{S}_t}\phi_i^{t+1},
\label{eq:agg_dec}\\
\theta_{t+1}
&=
\frac{1}{m_t}
\sum_{i\in\mathcal{S}_t}\theta_i^{t+1}.
\label{eq:agg_cls}
\end{align}
Each active client has equal aggregation weight, including for the
baselines. The private encoder is stored locally as $\psi_{i,t+1}$
after participation and never transmitted. Inactive clients retain
$\psi_{i,t+1}=\psi_{i,t}$ and use the latest shared state when they rejoin.

The reference encoder and decoder contain no BatchNorm. The classifier
is outside the warm-up computation and its running statistics remain
fixed during that phase. In Phase~2, classifier BatchNorm uses
training-mode statistics. The server averages its floating-point
state, including affine parameters, running means and running
variances. It copies non-floating buffers from the first contributing
state when weights are uniform.

\begin{algorithm}[H]
\caption{FusedSpaceFed training protocol}
\label{alg:fusedspacefed}
\small
\begin{algorithmic}[1]
\State \textbf{Initialize:} shared decoder $\phi_0$, shared classifier
$\theta_0$, and one persistent private encoder $\psi_{i,0}$ per client
\For{communication round $t=0,\ldots,T-1$}
    \State Select the active client set $\mathcal{S}_t$
    \State Broadcast $(\phi_t,\theta_t)$ to all $i\in\mathcal{S}_t$
    \For{each $i\in\mathcal{S}_t$ in parallel}
        \State Initialize $(\psi_i,\phi_i,\theta_i)
        \gets(\psi_{i,t},\phi_t,\theta_t)$
        \State Freeze the decoder parameters $\phi_i$
        \State Update only $\psi_i$ for $E_w$ epochs using
        $\mathcal{L}_{\mathrm{rec}}^{(i)}$
        \State Set $\psi_{i,t}^{\mathrm{warm}}\gets\psi_i$
        \State Unfreeze the decoder parameters $\phi_i$
        \State Update $(\psi_i,\phi_i,\theta_i)$ for $E$ epochs using only
        $\mathcal{L}_{\mathrm{cls}}^{(i)}$
        \State Store $\psi_{i,t+1}\gets\psi_i$ locally
        \State Send $(\phi_i,\theta_i)$ to the server
    \EndFor
    \State Set $\psi_{i,t+1}\gets\psi_{i,t}$ for all $i\notin\mathcal S_t$
    \State $\textstyle
    \phi_{t+1}\gets\frac{1}{|\mathcal{S}_t|}
    \sum_{i\in\mathcal{S}_t}\phi_i$
    \State $\textstyle
    \theta_{t+1}\gets\frac{1}{|\mathcal{S}_t|}
    \sum_{i\in\mathcal{S}_t}\theta_i$
\EndFor
\end{algorithmic}
\end{algorithm}

\subsection{Personalized Inference}\label{sec:inference}

FusedSpaceFed defines a family of client-conditioned predictors composed of a
shared decoder and classifier together with one private encoder for each
participating client. The logit vector for client~$i$ is
\begin{equation*}
o_i=\mathcal{C}_{\theta_T}
\left(x+D_{\phi_T}\!\left(E_{\psi_{i,T}}(x)\right)\right).
\end{equation*}
For a previously unseen client, one can initialize a private encoder
and optimize it with the reconstruction objective on unlabeled local
examples while holding the final decoder and classifier fixed.
The experiments evaluate client-conditioned predictors of
participating clients.

\paragraph{LLM use.} ChatGPT assisted manuscript editing and suggestions for related-work citations.

\section{Gradient-Dispersion Analysis}
\label{sec:theory}

We analyze how dual-space fusion changes the dispersion of
classifier-parameter gradients across clients. At communication round~$t$, the
analysis conditions on the current private encoders, shared decoder, and shared
classifier, allowing the original-input and fused-input gradient fields to be
compared at the same model state.

\subsection{Original and Fused Client Objectives}

Fix a communication round~$t$, an active client set $\mathcal{S}_t$, the shared
classifier parameters $\theta_t$, the shared decoder parameters $\phi_t$, and
the current private encoder parameters $\psi_{i,t}$. During this analysis, all
of these quantities are held fixed except for the argument $\theta$ with
respect to which classifier gradients are defined.

For the Digits fixed-state diagnostics, the encoder state comes from
the saved checkpoint before any local replay or adaptation on the probe.
For client~$i$, define the reference original-input objective
\begin{equation*}
F^{\mathrm{orig}}_i(\theta)
=
\mathbb{E}_{(x,y)\sim\mathcal{D}_i}
\left[
\ell_{\mathrm{task}}
\left(
\mathcal{C}_{\theta}(x),y
\right)
\right]
\end{equation*}
and the fused-input objective
\begin{equation*}
F_{i,t}^{\mathrm{fused}}(\theta)
=
\mathbb{E}_{(x,y)\sim\mathcal{D}_i}
\left[
\ell_{\mathrm{task}}
\left(
\mathcal{C}_{\theta}
\left(
x+D_{\phi_t}\!\left(E_{\psi_{i,t}}(x)\right)
\right),
y
\right)
\right].
\end{equation*}
Both are scalar loss functions, and their gradients are taken with respect to
the same classifier parameter vector:
\begin{equation*}
g_{i,t}^{\mathrm{orig}}=\nabla_{\theta}F_i^{\mathrm{orig}}(\theta_t),
\qquad
g_{i,t}^{\mathrm{fused}}=\nabla_{\theta}F_{i,t}^{\mathrm{fused}}(\theta_t).
\end{equation*}
Define the fusion-induced gradient difference
\begin{equation*}
b_{i,t}
=
g_{i,t}^{\mathrm{fused}}
-
g_{i,t}^{\mathrm{orig}}.
\end{equation*}
Let
\begin{equation*}
\begin{aligned}
\bar{g}_t^{s}
&= \frac{1}{m_t}
   \sum_{i\in\mathcal{S}_t} g_{i,t}^{s},
   \quad s\in\{\mathrm{orig},\mathrm{fused}\},\\
\bar{b}_t
&= \frac{1}{m_t}
\sum_{i\in\mathcal{S}_t} b_{i,t},
\end{aligned}
\end{equation*}
where $m_t=|\mathcal{S}_t|$.

\subsection{Exact Fixed-Round Decomposition}

The original and fused classifier-gradient dispersions are
\begin{align*}
\Gamma_t^{\mathrm{orig}}
&=
\frac{1}{m_t}
\sum_{i\in\mathcal{S}_t}
\left\|
g_{i,t}^{\mathrm{orig}}
-
\bar{g}_t^{\mathrm{orig}}
\right\|_2^2,\\
\Gamma_t^{\mathrm{fused}}
&=
\frac{1}{m_t}
\sum_{i\in\mathcal{S}_t}
\left\|
g_{i,t}^{\mathrm{fused}}
-
\bar{g}_t^{\mathrm{fused}}
\right\|_2^2.
\end{align*}

\begin{proposition}[Fixed-round gradient-dispersion identity]
\label{prop:fixed_round_decomposition}
At any fixed round~$t$,
\begin{equation}
\label{eq:exact_decomp}
\Gamma_t^{\mathrm{fused}}
=
\Gamma_t^{\mathrm{orig}}
+
B_t
+
\Phi_t,
\end{equation}
where
\begin{align*}
B_t
&=
\frac{1}{m_t}
\sum_{i\in\mathcal{S}_t}
\left\|
b_{i,t}-\bar{b}_t
\right\|_2^2
\geq 0,\\
\Phi_t
&=
\frac{2}{m_t}
\sum_{i\in\mathcal{S}_t}
\left\langle
g_{i,t}^{\mathrm{orig}}-\bar{g}_t^{\mathrm{orig}},
b_{i,t}-\bar{b}_t
\right\rangle .
\end{align*}
\end{proposition}

\begin{proof}
Because
\begin{equation*}
g_{i,t}^{\mathrm{fused}}
-
\bar{g}_t^{\mathrm{fused}}
=
\left(
g_{i,t}^{\mathrm{orig}}
-
\bar{g}_t^{\mathrm{orig}}
\right)
+
\left(
b_{i,t}-\bar{b}_t
\right),
\end{equation*}
expanding the squared Euclidean norm and averaging over
$i\in\mathcal{S}_t$ gives
\begin{align*}
\Gamma_t^{\mathrm{fused}}
&=
\frac{1}{m_t}
\sum_{i\in\mathcal{S}_t}
\left\|
g_{i,t}^{\mathrm{orig}}
-
\bar{g}_t^{\mathrm{orig}}
\right\|_2^2\\
&\quad+
\frac{1}{m_t}
\sum_{i\in\mathcal{S}_t}
\left\|
b_{i,t}-\bar{b}_t
\right\|_2^2\\
&\quad+
\frac{2}{m_t}
\sum_{i\in\mathcal{S}_t}
\left\langle
g_{i,t}^{\mathrm{orig}}-\bar{g}_t^{\mathrm{orig}},
b_{i,t}-\bar{b}_t
\right\rangle\\
&=
\Gamma_t^{\mathrm{orig}}+B_t+\Phi_t.
\end{align*}
\end{proof}

\begin{corollary}[Fixed-round reduction condition]
\label{cor:fixed_round_reduction}
At the fixed state considered above,
\begin{equation*}
\Gamma_t^{\mathrm{fused}}
<
\Gamma_t^{\mathrm{orig}}
\quad\Longleftrightarrow\quad
B_t+\Phi_t<0.
\end{equation*}
\end{corollary}

The term $B_t$ measures the additional cross-client variability introduced by
the fusion-induced gradient differences. The cross-term $\Phi_t$ is negative
when these differences tend to oppose the original client deviations from
their mean. Therefore, fusion is associated with lower dispersion only when
the negative cross-covariance is sufficiently large to compensate for
$B_t$.

Corollary~\ref{cor:fixed_round_reduction} gives a diagnostic at a fixed
state. The identity follows from expanding a squared norm and applies
to any pair of gradient fields on the same client set. A negative
$\Phi_t$ means that the centered fusion-induced gradient differences
oppose the centered original-input gradients on average. A decrease
requires $\Phi_t<-B_t$. Whether this inequality holds is an empirical
question for each trained checkpoint.
On Digits the ratio $\Gamma^{\mathrm{fused}}/\Gamma^{\mathrm{orig}}$
is approximately one at initialization. At round 300 its per-seed
mean is 0.792 with frozen BatchNorm statistics and 0.148 with batch
statistics. The condition holds in four and five of five seeds,
respectively (Appendix~\ref{app:digits_gradients}).

Phase~2 lets each private encoder adjust its client-conditioned input
to the shared task. The gradient probe tests whether the resulting
adjustment offsets the original client deviations.

The classifier is shared by all compared methods and is the block used
for cross-method diagnostics. For FusedSpaceFed, let $\Gamma_{t,\theta}$
and $\Gamma_{t,\phi}$ denote the centered dispersion of classifier and
decoder task gradients on the same client set and probe. With the
Euclidean norm on the concatenated parameter vector,
$\Gamma_{t,(\theta,\phi)}^{\mathrm{fused}}
=\Gamma_{t,\theta}^{\mathrm{fused}}+\Gamma_{t,\phi}^{\mathrm{fused}}$.
The original-input loss is independent of the decoder, so
$\Gamma_{t,\phi}^{\mathrm{orig}}=0$. Joint shared-gradient dispersion
decreases at a fixed state only when
$B_{t,\theta}+\Phi_{t,\theta}+\Gamma_{t,\phi}^{\mathrm{fused}}<0$.

\paragraph{Relation to a single SGD update.}
For a single classifier SGD step from the common state $\theta_t$
with a fixed learning rate $\eta>0$, let
$\Delta_{i,t}^s=-\eta g_{i,t}^s$ and
$\bar{\Delta}_t^s=m_t^{-1}\sum_{i\in\mathcal{S}_t}\Delta_{i,t}^s$,
where $s\in\{\mathrm{orig},\mathrm{fused}\}$. Then
\begin{equation*}
\frac{1}{m_t}\sum_{i\in\mathcal{S}_t}
\left\|\Delta_{i,t}^s-\bar{\Delta}_t^s\right\|_2^2
=\eta^2\Gamma_t^s.
\end{equation*}
Thus, at the same learning rate, lower absolute gradient dispersion
implies lower dispersion of single-step classifier updates, even without
stronger directional agreement.

The reported probes measure the classifier block. The joint criterion
also requires measuring the decoder term at the same state and for the
same clients. This blockwise identity concerns gradients at a common
checkpoint. Realized local updates after several optimizer steps are a
different quantity.

Appendix~\ref{app:controlled_label_skew} tracks the condition at
rounds 10 and 100 under three levels of label skew. It holds in
more seeds at round 100 in each setting. Average normalized
dispersion differs little between FusedSpaceFed and FedAvg
within a given split, even where absolute dispersion differs.

\subsection{Communication Complexity}

Let $S_C$ and $S_D$ denote the numbers of transmitted scalar values in the
classifier and decoder states, respectively, and let $m_t=|\mathcal{S}_t|$.
At round~$t$, the server sends one classifier and one decoder state to every
active client, and every active client returns the corresponding updated
states. The resulting bidirectional communication is
$\mathrm{Comm}_t^{\mathrm{FusedSpaceFed}}=2m_t(S_C+S_D)$
transmitted scalar values. If all scalars use $b$ bytes, this is
$2m_t(S_C+S_D)b$ bytes. With mixed state dtypes, the byte count is twice
the participant count times the sum of tensor sizes in bytes.

The private encoder is neither uploaded nor downloaded. Relative to FedAvg and
FedProx using the same classifier, FusedSpaceFed therefore communicates an
additional $2m_tS_D$ scalar values per round. For the convolutional decoder,
$S_D$ is determined by the channel widths, convolutional kernels, upsampling
layers, and skip-connection processing blocks. SCAFFOLD additionally maintains
client and server control variates, with communication determined by the
specific control-variate implementation.

\section{Experimental Evaluation}\label{sec:experiments}

We evaluate FusedSpaceFed on twelve MedMNIST
datasets~\cite{medmnistv2}, writer-level FEMNIST~\cite{caldas2018leaf},
and the five-domain Digits benchmark~\cite{li2021fedbn}.

For the main MedMNIST experiments, we distribute the official training split
across 10 clients using a class-wise Dirichlet allocation with
$\alpha\in\{0.05,0.1,0.2,0.5,1.0\}$. Lower values of $\alpha$ produce more
concentrated client label distributions. Every official training example is
assigned to exactly one client.
We compare FusedSpaceFed with three established federated learning reference methods:
\begin{itemize}
\item \textbf{FedAvg}~\cite{mcmahan2017communication}: Standard baseline using parameter averaging.
\item \textbf{FedProx}~\cite{li2018federated}: Adds a proximal term to stabilize local updates.
\item \textbf{SCAFFOLD}~\cite{karimireddy2020scaffold}: Uses control variates to correct client drift.
\end{itemize}

All methods use the same ResNet20-v2 classifier architecture. Within each
independent run, each method starts from the
same classifier initialization and uses the same client partition. FusedSpaceFed
additionally uses the compact U-Net architecture described in
Section~\ref{sec:method}.

MedMNIST images are loaded from the official $64\times64$ release and resized
to $32\times32$. Training uses 50 communication rounds, 3 local classification
epochs per round, and full participation of all medical clients.
FusedSpaceFed performs one additional encoder warm-up epoch at the beginning of
each round. The MedMNIST batch size is 128. The classifier is optimized using
SGD with learning rate $0.01$, while the encoder and decoder are optimized
using Adam~\cite{kingma2015adam} with learning rate $0.001$. FedProx uses proximal coefficient
$\mu=0.01$. Client states are aggregated using a uniform client average.

FedAvg, FedProx and SCAFFOLD use client SGD. The shared FusedSpaceFed
classifier also uses SGD. FusedSpaceFed uses Adam for its private
encoder and shared decoder. Client-side adaptive updates can change
the limiting solution of federated averaging
\cite{reddi2021adaptive,wang2021localadaptivity}. The optimizer and
local training budget therefore remain part of the end-to-end
comparison. The Digits comparison in Section~\ref{sec:capacity_compute}
controls active parameter count and counted FLOPs.

Results in the main medical tables are means over five independent
runs. We evaluate the official test split after the final round. The
reference MedMNIST configuration uses seeds 41--45. FedAvg, FedProx,
and SCAFFOLD use the final shared classifier. For FusedSpaceFed, each
private encoder is combined with the final shared decoder and
classifier and evaluated on the same official test split, including
classes absent from the client's training split. Each of the ten
resulting test metrics has equal weight within a seed.

The bottleneck width was selected from
$d_z\in\{8,16,32,64\}$ using the official validation split. Selection was
performed separately for each MedMNIST dataset using the validation accuracy
of FusedSpaceFed. The selected value was then fixed for all test
evaluations and all heterogeneity settings of that dataset. The resulting values are reported in the
``Best $d_z$'' columns of Tables~\ref{tab:performance} and
\ref{tab:performance_1}.

ChestMNIST is multi-label. To construct its Dirichlet client partition, each
training example is assigned a single proxy stratum: the first positive label
is used when at least one finding is present, and samples without any positive
finding are assigned to an additional ``no finding'' stratum. This proxy is
used only for partitioning. The original multi-label target vector is retained
for training and evaluation, which use binary cross-entropy with logits.
For ChestMNIST, predictions are obtained by thresholding each sigmoid output at
$0.5$, and accuracy denotes the mean element-wise agreement across samples and
labels.

This measure depends on the decision threshold and can be influenced
by common negative labels. The reported ChestMNIST results quantify
thresholded agreement over label decisions.

\subsection{Performance Across Medical Datasets}

\begin{table}[t]
\centering
\caption{Mean test accuracy (\%) under strong MedMNIST label skew ($\alpha=0.05$).}
\label{tab:performance}
\small
\begin{adjustbox}{max width=\linewidth}
\begin{tabular}{lccccc}
\toprule
Dataset & FedAvg & FedProx & SCAFFOLD & \textbf{FusedSpaceFed} & Best $d_z$ \\
\midrule
Path & 53.45 & 48.11 & 39.90 & \textbf{60.77} & 16 \\
Chest & 90.28 & 89.93 & 89.44 & \textbf{93.22} & 32 \\
Derma & 67.70 & 65.94 & 63.35 & \textbf{69.60} & 16 \\
OCT & 41.56 & 42.50 & 38.69 & \textbf{46.25} & 8 \\
Pneumonia & 69.12 & 70.24 & 70.01 & \textbf{72.95} & 16 \\
Retina & 48.13 & 49.69 & 48.75 & \textbf{53.00} & 64 \\
Breast & 80.25 & 79.33 & 77.78 & \textbf{81.61} & 32 \\
Blood & 53.87 & 47.38 & 45.68 & \textbf{58.83} & 16 \\
Tissue & 35.65 & 33.28 & 34.74 & \textbf{38.21} & 32 \\
OrganA & 23.65 & 25.12 & 19.72 & \textbf{26.01} & 16 \\
OrganC & 22.81 & 24.64 & 18.96 & \textbf{24.76} & 32 \\
OrganS & 22.55 & 21.96 & 20.12 & \textbf{24.11} & 32 \\
\bottomrule
\end{tabular}
\end{adjustbox}
\end{table}

Tables~\ref{tab:performance} and~\ref{tab:performance_1} report test
accuracy in two Dirichlet settings. FusedSpaceFed has the highest
reported mean on all twelve datasets at $\alpha=0.05$. The differences
over the best respective baseline range from 0.12 to 7.32 percentage
points. It has the highest reported mean on nine datasets at
$\alpha=0.50$. Section~\ref{sec:stress_test} gives the separate
PathMNIST sensitivity sweep.

For the four datasets in Table~\ref{tab:gradient}, we measure terminal
classifier-gradient dispersion at $\alpha=0.05$. We use one
deterministic training mini-batch from each of the ten clients and the
ResNet20-v2 classifier at each method's own final checkpoint. For
FusedSpaceFed, each batch is transformed with the corresponding
private encoder and the final shared decoder.

For a fixed uniformly weighted objective $F=M^{-1}\sum_{i=1}^{M}F_i$
at a solution $w^\star$ with $\nabla F(w^\star)=0$,
the heterogeneity measure $\zeta_*^2=M^{-1}\sum_i
\|\nabla F_i(w^\star)\|^2$ equals the centered population gradient
dispersion at that solution \cite{woodworth2020minibatch}.
This motivates reporting absolute dispersion at each method's own
terminal checkpoint. Our measurements use finite training probes and,
for FusedSpaceFed, the classifier block at frozen encoder and decoder
states. They do not establish stationarity or a convergence rate for
the jointly trained model.

The two-class experiment restricts each client to examples of two
assigned classes. The reference partitioner shuffles the class order
with the run seed and assigns classes cyclically, requiring distinct
labels within each client. It shuffles the examples of each class and
splits them as evenly as possible among assigned clients. Earlier
holders receive any extra examples. Each training example is assigned
exactly once.

Table~\ref{tab:pathological} gives the main two-class results.
FusedSpaceFed has the highest reported mean on all four datasets.

\begin{table}[t]
\centering
\caption{Mean test accuracy (\%) under moderate MedMNIST label skew ($\alpha=0.50$).}
\label{tab:performance_1}
\small
\begin{adjustbox}{max width=\linewidth}
\begin{tabular}{lccccc}
\toprule
Dataset & FedAvg & FedProx & SCAFFOLD & \textbf{FusedSpaceFed} & Best $d_z$ \\
\midrule
Path      & 90.49 & 90.70 & 88.38 & \textbf{91.68} & 16 \\
Chest     & 94.25 & 93.03 & 93.65 & \textbf{95.25} & 32 \\
Derma     & 72.19 & 72.20 & 68.64 & \textbf{72.55} & 16 \\
OCT       & 67.72 & \textbf{70.23} & 67.69 & 69.88 & 8 \\
Pneumonia & 82.26 & 81.60 & 82.79 & \textbf{83.42} & 16 \\
Retina    & 60.13 & 61.23 & 61.97 & \textbf{62.60} & 64 \\
Breast    & 85.35 & 83.34 & 83.43 & \textbf{85.70} & 32 \\
Blood     & \textbf{90.43} & 86.51 & 87.00 & 90.18 & 16 \\
Tissue    & 61.65 & 59.56 & 60.89 & \textbf{64.33} & 32 \\
OrganA    & 81.27 & 81.88 & 80.44 & \textbf{82.23} & 16 \\
OrganC    & 79.42 & 77.51 & 79.50 & \textbf{80.16} & 32 \\
OrganS    & \textbf{69.56} & 69.17 & 67.50 & 69.45 & 32 \\
\bottomrule
\end{tabular}
\end{adjustbox}
\end{table}

\begin{table}[t]
\centering
\caption{Terminal absolute classifier-gradient dispersion $\Gamma_T$
at each method's own checkpoint for $\alpha=0.05$, using one
deterministic training mini-batch per client ($m_T=10$).}
\label{tab:gradient}
\small
\setlength{\tabcolsep}{2pt}
\begin{tabular}{@{}lcccc@{}}
\toprule
Dataset & FedAvg & FedProx & SCAFFOLD & \textbf{FusedSpaceFed} \\
\midrule
Path   & 10.68 & 13.89 & 19.91 & \textbf{8.12} \\
Derma  & 10.27 & 11.98 & 24.10 & \textbf{8.43} \\
Retina & 10.05 & 10.19 & 42.53 & \textbf{9.94} \\
Blood  & 8.65  & 10.14 & 13.60 & \textbf{7.32} \\
\bottomrule
\end{tabular}
\end{table}

\begin{table}[t]
\centering
\caption{Mean test accuracy (\%) under two-class partitioning. The
PathMNIST comparison summarizes the main experiment across runs.}
\label{tab:pathological}
\small
\setlength{\tabcolsep}{2pt}
\begin{tabular}{@{}lcccc@{}}
\toprule
Dataset & FedAvg & FedProx & SCAFFOLD & \textbf{FusedSpaceFed} \\
\midrule
Path   & 20.49 & 19.66 & 17.16 & \textbf{50.94} \\
Derma  & 25.75 & 24.43 & 22.46 & \textbf{48.15} \\
Retina & 34.37 & 33.02 & 26.61 & \textbf{49.26} \\
Blood  & 18.22 & 19.48 & 18.10 & \textbf{30.60} \\
\bottomrule
\end{tabular}
\end{table}

\subsection{Stress Test}\label{sec:stress_test}
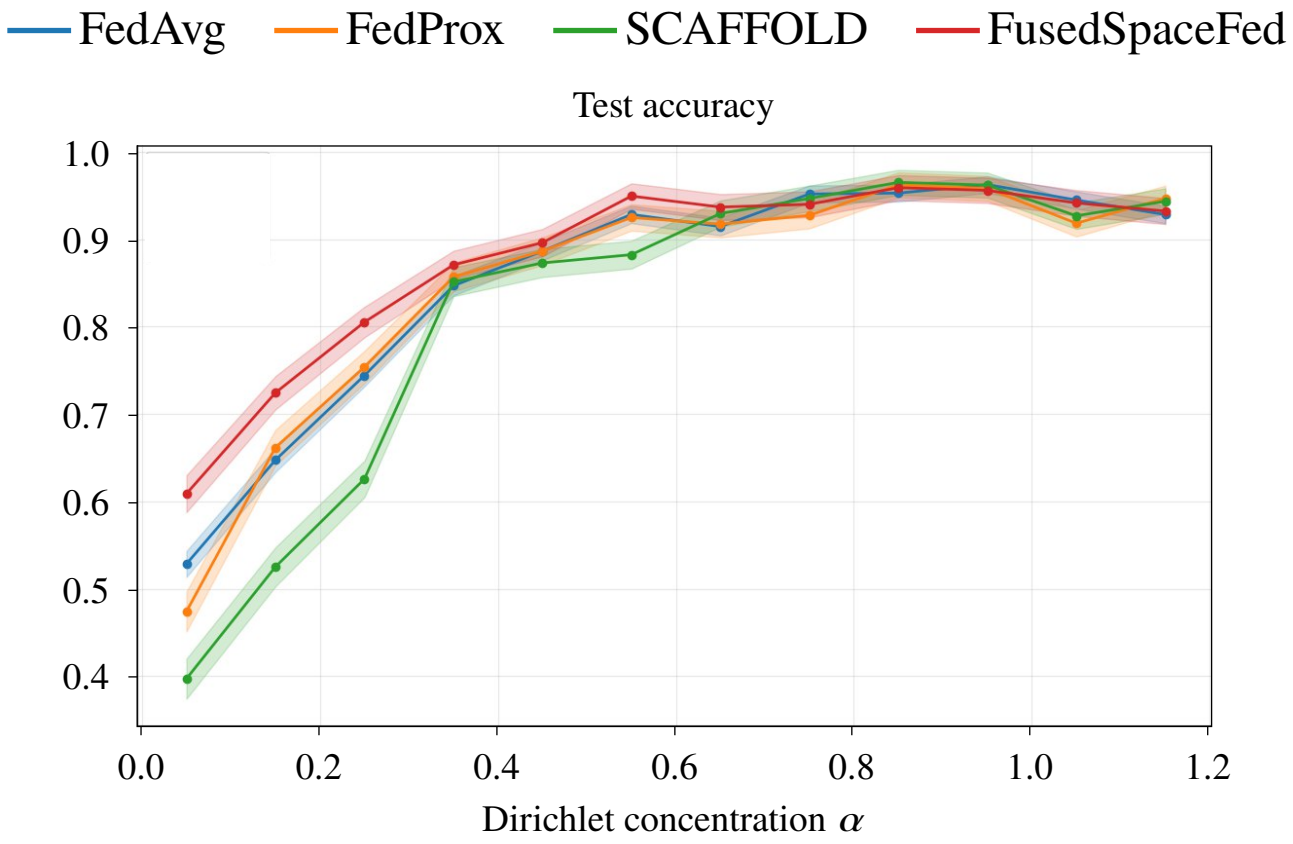
\begin{figure}[t]
\centering
\definecolor{stressavg}{HTML}{1F77B4}
\definecolor{stressprox}{HTML}{FF7F0E}
\definecolor{stressscaffold}{HTML}{2CA02C}
\definecolor{stressfused}{HTML}{D62728}
{\small
\textcolor{stressavg}{\rule[.5ex]{12pt}{1pt}}\,FedAvg\quad
\textcolor{stressprox}{\rule[.5ex]{12pt}{1pt}}\,FedProx\quad
\textcolor{stressscaffold}{\rule[.5ex]{12pt}{1pt}}\,SCAFFOLD\quad
\textcolor{stressfused}{\rule[.5ex]{12pt}{1pt}}\,FusedSpaceFed
\par}\smallskip
\begin{tikzpicture}[x=.183pt,y=.183pt,every node/.style={font=\scriptsize,text=black}]
  \begin{scope}
    \clip (0,0) rectangle (1105,597);
    \node[anchor=south west,inner sep=0] at (-67,-58)
      {\includegraphics[width=217.587pt]{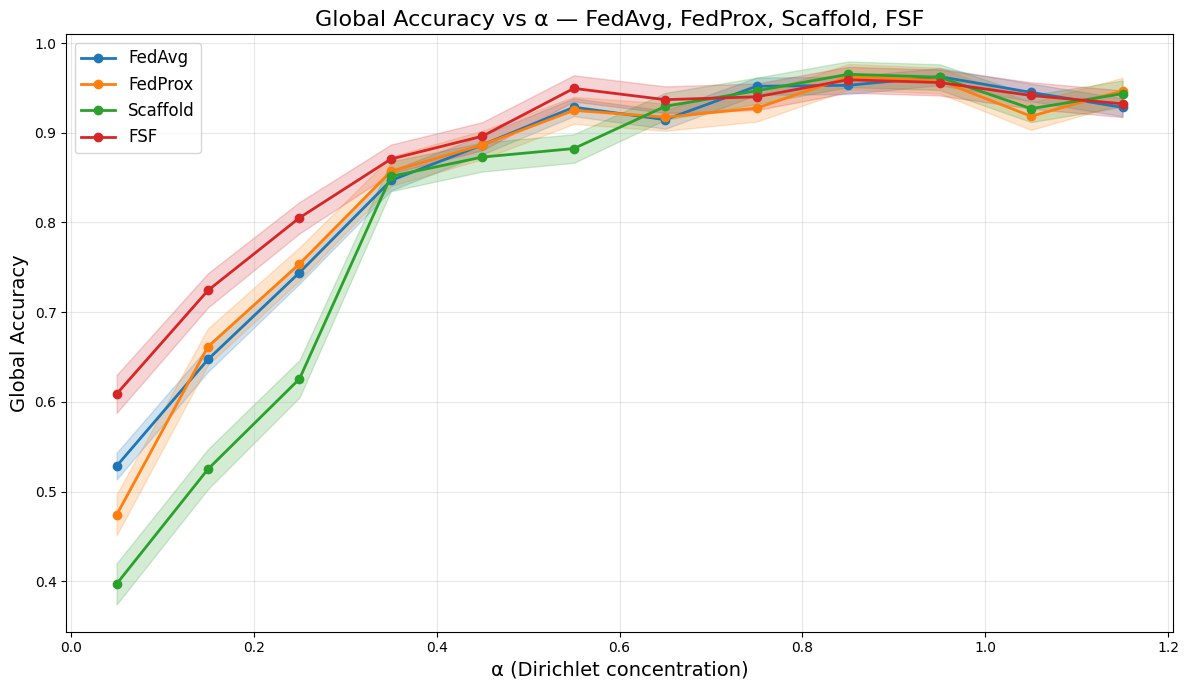}};
    \fill[white] (8,478) rectangle (136,589);
  \end{scope}
  \draw[black,line width=.25pt] (0,0) rectangle (1105,597);
  \foreach \x/\value in {4/0.0,187/0.2,370/0.4,553/0.6,735/0.8,918/1.0,1101/1.2}{
    \draw[black,line width=.25pt] (\x,0)--(\x,-9);
    \node[anchor=north] at (\x,-11) {\value};
  }
  \foreach \y/\value in {51/0.4,140/0.5,230/0.6,320/0.7,410/0.8,499/0.9,589/1.0}{
    \draw[black,line width=.25pt] (0,\y)--(-9,\y);
    \node[anchor=east] at (-11,\y) {\value};
  }
  \node at (552,636) {Test accuracy};
  \node at (552,-95) {Dirichlet concentration $\alpha$};
\end{tikzpicture}
\caption{PathMNIST test accuracy versus Dirichlet concentration $\alpha$. Dots indicate means across five runs, and shaded areas show the corresponding standard deviations.}
\label{fig:dirichlet_breakdown_curve}
\end{figure}

\begin{figure}[t]
\centering
\definecolor{stressavg}{HTML}{1F77B4}
\definecolor{stressprox}{HTML}{FF7F0E}
\definecolor{stressscaffold}{HTML}{2CA02C}
\definecolor{stressfused}{HTML}{D62728}
{\small
\textcolor{stressavg}{\rule[.5ex]{12pt}{1pt}}\,FedAvg\quad
\textcolor{stressprox}{\rule[.5ex]{12pt}{1pt}}\,FedProx\quad
\textcolor{stressscaffold}{\rule[.5ex]{12pt}{1pt}}\,SCAFFOLD\quad
\textcolor{stressfused}{\rule[.5ex]{12pt}{1pt}}\,FusedSpaceFed
\par}\smallskip
\begin{tikzpicture}[x=.183pt,y=.183pt,every node/.style={font=\scriptsize,text=black}]
  \begin{scope}
    \clip (0,0) rectangle (1111,598);
    \node[anchor=south west,inner sep=0] at (-62,-58)
      {\includegraphics[width=217.587pt]{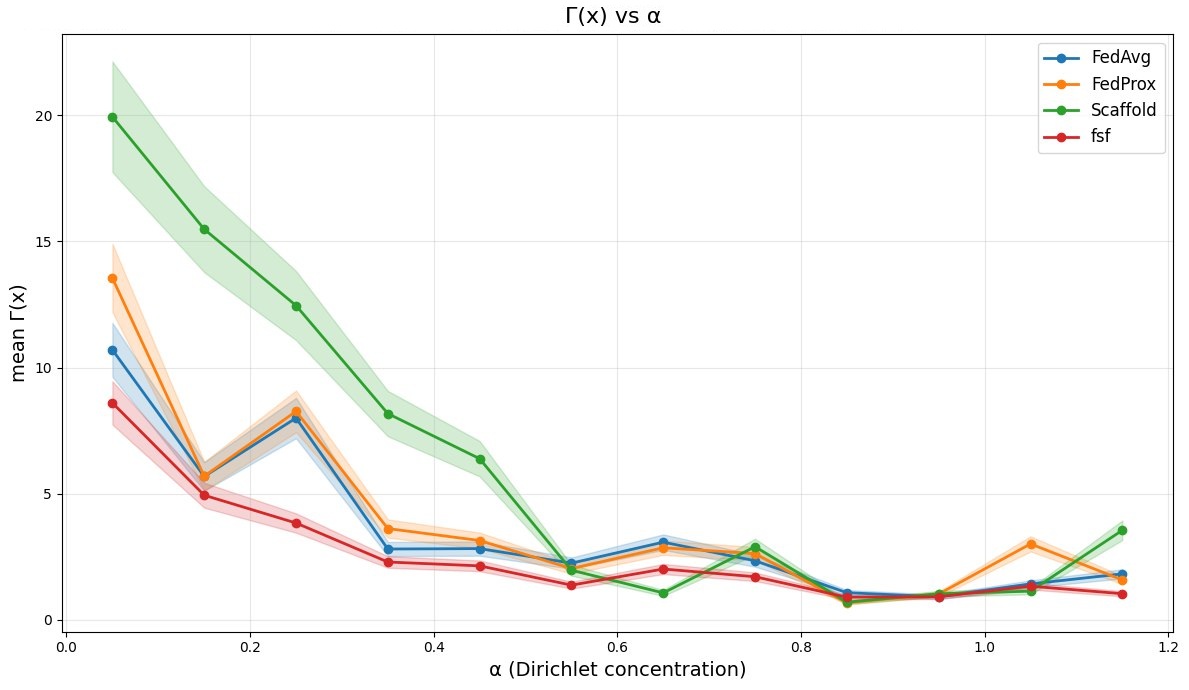}};
    \fill[white] (976,478) rectangle (1102,589);
  \end{scope}
  \draw[black,line width=.25pt] (0,0) rectangle (1111,598);
  \foreach \x/\value in {4/0.0,188/0.2,372/0.4,555/0.6,739/0.8,923/1.0,1106/1.2}{
    \draw[black,line width=.25pt] (\x,0)--(\x,-9);
    \node[anchor=north] at (\x,-11) {\value};
  }
  \foreach \y/\value in {12/0,138/5,264/10,391/15,517/20}{
    \draw[black,line width=.25pt] (0,\y)--(-9,\y);
    \node[anchor=east] at (-11,\y) {\value};
  }
  \node at (555,636) {Terminal classifier-gradient dispersion $\Gamma_T$};
  \node at (555,-95) {Dirichlet concentration $\alpha$};
\end{tikzpicture}
\caption{PathMNIST terminal absolute classifier-gradient dispersion $\Gamma_T$ from Equation~\eqref{eq:gradient_dissimilarity}, measured at each method's own final checkpoint. Dots show means across five runs, and shaded areas show standard deviations.}
\label{fig:dissimilarity_breakdown_curve}
\end{figure}

We perform a separate PathMNIST sweep using
$\alpha_j=0.05+0.10j$ for $j=0,\ldots,11$.
Lower values produce more concentrated client label distributions.
Figures~\ref{fig:dirichlet_breakdown_curve}
and~\ref{fig:dissimilarity_breakdown_curve} show the resulting
test accuracy and absolute classifier-gradient dispersion.

We train the four methods on PathMNIST for every
value in the stress-test grid and record test accuracy and classifier-gradient
dissimilarity after the final communication round. As shown in
Figure~\ref{fig:dirichlet_breakdown_curve}, accuracy decreases for all methods
as the client partitions become more concentrated. FusedSpaceFed maintains the
highest accuracy in the strongest-skew portion of the sweep, while the
differences among methods narrow as $\alpha$ increases.
Figure~\ref{fig:dissimilarity_breakdown_curve} shows absolute
classifier-gradient dispersion at each method's own final checkpoint.
FusedSpaceFed has lower dispersion in the most heterogeneous
settings.

\subsection{FEMNIST Benchmark}

FEMNIST from LEAF~\cite{caldas2018leaf} provides natural writer-level
heterogeneity. We retain the official train and test splits and
treat each writer as one client. Private encoder states and SCAFFOLD
control variates persist between participations.

The reference configuration takes writers with nonempty training data
and a corresponding official LEAF test split. Eligible writers are
shuffled with selection seed 41. The default retains up to 3,400 and
samples up to 340 without replacement per round. It uses ResNet20-v2
with 62 output classes, $d_z=64$, 50 communication rounds, one
warm-up epoch and three classification epochs. Batches contain up to
256 examples. The SGD and Adam learning rates are 0.01 and 0.001,
respectively, and the default run seeds are 41--45. Grayscale
$28\times28$ inputs are bilinearly resized to $32\times32$.

FedAvg, FedProx and SCAFFOLD use a shared classifier, whereas FusedSpaceFed
combines the shared decoder and classifier with writer-specific private
encoders. We therefore report writer-conditioned personalized test
performance: the test examples of each writer are processed using that
writer's private encoder together with the final shared decoder and
classifier. The reference evaluator uses the initialized encoder for
writers that received no local updates. It pools predictions across
the selected writers before computing sample-weighted accuracy, macro
F1, and balanced accuracy. Macro F1 averages the classwise F1 scores,
and balanced accuracy averages the recall over the classes present in
the targets.

Gradient dissimilarity is evaluated after the final round using one
deterministic batch from each of 50 seeded writers and gradients with respect
to the classifier parameters only. Table~\ref{tab:femnist_results} reports the
mean results over five independent runs. FusedSpaceFed obtains the highest
writer-conditioned accuracy and the lowest measured final-round classifier
gradient dissimilarity among the evaluated methods.

\begin{table}[t]
\centering
\caption{Natural writer-level FEMNIST. Predictions use each writer's
test examples. The dispersion $\Gamma_T$ uses one deterministic
training batch from each of 50 seeded writers at each method's final
checkpoint. Entries report means and sample standard deviations across
five runs.}
\label{tab:femnist_results}
\small
\begin{adjustbox}{max width=\linewidth}
\begin{tabular}{lcccc}
\toprule
Method & Accuracy & $\Gamma_T$ & Macro F1 & Balanced Accuracy \\
\midrule
FedAvg    & 85.49 $\pm 0.24$   & 0.83 $\pm 0.01$ & 66.87 $\pm 0.19$ & 67.09 $\pm 0.20$ \\
FedProx   & 84.73 $\pm 0.18$   & 0.81 $\pm 0.02$  & 64.16 $\pm 0.15$ & 65.81 $\pm 0.17$ \\
SCAFFOLD  & 84.51 $\pm 0.32$  & 0.78 $\pm 0.02$  & 65.68 $\pm 0.26$ & 66.46 $\pm 0.30$ \\
\textbf{FusedSpaceFed} & \textbf{86.82 $\pm 0.26$} & \textbf{0.71 $\pm 0.02$} & \textbf{68.77 $\pm 0.21$} & \textbf{68.38 $\pm 0.19$} \\
\bottomrule
\end{tabular}
\end{adjustbox}
\end{table}
\paragraph{Contextual comparison with FedRep.}
Separately from the writer-level benchmark above, we evaluate FusedSpaceFed
on a reconstructed ten-letter setting inspired by
Collins et al.~\cite{collins2021fedrep}: 150 synthetic clients, three classes per client,
and 10\% participation. With validation-selected learning rates, we
average rounds 191--200 within each of five seeds.
We obtain $79.05\pm2.68\%$ on our reconstructed partition.
Collins et al.\ report $78.56\%$ for FedRep on their partition
\cite{collins2021fedrep}. The class pools available to us change
the quotas of 105 of 150 clients, so the two results are contextual
references. Table~\ref{tab:femnist_results} gives the comparison
on a common natural writer-level partition.
Appendix~\ref{app:fedrep_comparison} documents the reconstructed setting.

\subsection{Feature Heterogeneity on Digits}
\label{sec:feature_heterogeneity_digits}

We further evaluate FusedSpaceFed on the five-domain Digits benchmark
considered by Li et al.~\cite{li2021fedbn}, comprising MNIST, SVHN, USPS,
SynthDigits, and MNIST-M. Each domain defines one client, providing a
common ten-class recognition task with heterogeneous image characteristics
across clients. Each client has 743 training examples, and all five clients
participate in each of 300 communication rounds. With hyperparameters
selected on a held-out validation split, FusedSpaceFed obtains a
final-round test accuracy of $85.86\pm0.85\%$, averaged uniformly across
domains and reported as mean $\pm$ sample standard deviation over five
independent runs.

The published uniform-domain means are 82.68\% for FedAvg, 82.68\%
for FedProx, and 85.22\% for FedBN. FusedSpaceFed has the highest
reported uniform-domain mean (85.86\%) and the highest reported
mean on MNIST, SynthDigits, and MNIST-M. FedBN leads on SVHN and USPS.
The baseline values come from separate published runs on the five-domain
benchmark. Appendix~\ref{app:feature_heterogeneity_digits} reports the
per-domain results and evaluation protocol.

\paragraph{Component analysis.}
On Digits, adding the original input to the decoder output improves
uniform-domain accuracy by $1.00\pm1.22$ percentage points across paired
seeds. The full model differs from the no-warm-up variant by
$+0.15\pm0.53$ points and from the shared-encoder variant by
$-0.32\pm0.58$ points. The shared encoder scores slightly higher on
average in this feature-heterogeneous setting. See
Appendix~\ref{app:digits_ablation} for full results and paired differences.

The controlled study in Appendix~\ref{app:controlled_label_skew} keeps
the acquisition transformations fixed and varies label skew.
With $\alpha=0.1$, the complete pipeline gains 4.7, 18.9, and 6.4
percentage points over the shared-encoder, no-warm-up, and decoder-only
variants, respectively, in two paired seeds. With $\alpha=0.5$, the
corresponding gains are smaller.

\subsection{Capacity and Computational Budget}
\label{sec:capacity_compute}

Using the same Digits setting and the five FusedSpaceFed runs reported
above, we additionally compare with a capacity- and compute-matched
FedAvg variant. The FedAvg classifier is widened to closely match the
number of active trainable parameters per client, and its local
optimization budget is adjusted to match the final training FLOPs of
FusedSpaceFed, including the reconstruction warm-up. Both methods use
the same data partition, preprocessing and evaluation protocol, with
hyperparameters selected separately on a common validation split.
Across five paired seeds, the final-round test accuracy, averaged
uniformly across the five domains, is $85.86\pm0.85\%$ for FusedSpaceFed
and $82.06\pm0.22\%$ for FedAvg (mean $\pm$ sample standard deviation
across runs).

The enlarged FedAvg obtains 82.06\% in our runs, 0.62 percentage points
below the published five-domain reference mean of 82.68\%.
The paired comparison matches trainable parameter counts and counted
training FLOPs under the accounting convention in
Appendix~\ref{app:capacity_compute_comparison}.

\section{Conclusion}\label{sec:conclusion}

FusedSpaceFed's clearest predictive gains occur under severe label
skew among the evaluated methods. Fixed-state probes show that the
learned input correction can reduce the absolute spread of classifier
gradients, primarily through gradient magnitude.

The controlled digits experiment suggests that the contribution of
private encoders and reconstruction warm-up depends on the label
skew. Its two-seed ablations are exploratory. The five-domain Digits
results show smaller differences and a slightly higher mean for
the shared-encoder variant.

\subsection{Current Limitations}

The evaluated predictors use persistent private encoders. Adaptation
with an initialized encoder at a held-out site remains an open
empirical question. The MedMNIST experiments induce label skew using
synthetic partitions. Digits tests feature heterogeneity outside clinical
imaging. Comparisons with published personalized baselines provide
context, while comparisons with identical settings are limited to our
in-house baselines.

The dispersion probes use finite batches and measure the classifier
block. The cost study matches active parameter counts and counted FLOPs
on Digits, with separate validation searches. It does not characterize
peak memory or end-to-end running time. The medical tables report point
estimates. ChestMNIST accuracy measures thresholded agreement.
The evaluation does not assess clinical fairness, threshold-independent
multilabel performance, or formal privacy guarantees.

\subsection{Future Research Directions}

A direct test of the adaptation rule in Section~\ref{sec:inference}
would hold out one domain at a time and tune on the remaining domains.
The held-out domain can be used to adapt the new encoder on unlabeled
examples disjoint from test data. A common test split would then compare
raw inputs, fusion before adaptation, and fusion after adaptation.
Other experiments can measure dispersion of the actual local updates
before aggregation, compare the decoder block across checkpoints, and
evaluate personalized baselines under matched budgets. For ChestMNIST,
per-label AUROC from the sigmoid scores would complement the thresholded
accuracy.

Future work includes testing Eva optimizers~\cite{dicecco2027eva} for local training and assessing their effect on client drift. DAC layers~\cite{metta2024increasing,metta2025daccladag,metta2025increasing} and SwitchPath activations~\cite{dicecco2025switchpath,dicecco2025switchpathds} could be tested in private encoders under label skew. GloNet-based dynamic depth control, as explored in SCALE-RL~\cite{dicecco2024glonets,veglio2026scale}, could adapt encoder capacity to client resources while preserving a common decoder interface.

\section*{Reproducibility and Data Sources}

Appendix~\ref{app:repro_details} describes the reference implementation,
partitioning and evaluation settings. The implementation repository is
\url{https://github.com/CuriosAI/FusedSpaceFed}. Appendices~\ref{app:fedrep_comparison}
and~\ref{app:capacity_compute_comparison} give calibration details for the
reconstructed FEMNIST and Digits studies. MedMNIST v2 is distributed
under CC BY 4.0, with DermaMNIST under CC BY-NC 4.0
(\url{https://medmnist.com/v2}). Natural FEMNIST uses the LEAF writer
split~\cite{caldas2018leaf}. The reconstructed letter benchmark uses
NIST Special Database 19
(\url{https://www.nist.gov/srd/nist-special-database-19}).
The constituent datasets of the five-domain Digits benchmark follow
Li et al.~\cite{li2021fedbn}.


\clearpage
\appendix
\renewcommand*{\theHsection}{appendix.\Alph{section}}
\section{Reconstructed FEMNIST Comparison with Published Baselines}
\label{app:fedrep_comparison}

\subsection{Scope and data reconstruction}

This experiment places FusedSpaceFed alongside the published FEMNIST
results of Collins et al.~\cite{collins2021fedrep}. We construct 150 synthetic clients
from the ten lowercase letters a--j, with three classes per client.

We use the NIST Special Database 19 \texttt{by\_class.zip} archive,
specifically the \texttt{train\_}\textit{class} PNG directories.
Images are converted to grayscale $28\times28$ inputs in $[0,1]$, preserving
orientation, with no augmentation. Following the historical generator's
recipe, each class pool contains at most 4,000 images. Client $i$, indexed
from zero, receives classes $(i+j)\bmod10$, $j=0,1,2$, with requested
per-class count $\lfloor(\exp Z_i+100)/3\rfloor$, where
$Z_i\sim\mathcal{N}(4,1)$; the data seed is 20261003.

The requested totals exceed the available pools for f (2,555 requested,
2,493 available), i (3,078; 2,788), and j (3,196; 1,920). For these classes
only, we reduce each client's quota proportionally and allocate integer
remainders in decreasing fractional-remainder order, breaking ties by
client ID. This changes the quotas of 105 clients. All assigned classes
are retained, and each source image is assigned at most once globally.
Each client is shuffled and split into $\lfloor0.9N_i\rfloor$ training
examples and the remaining test examples, using split seed 20261004.
The resulting fixed partition contains 25,339 images: 22,736 training and
2,603 test, with disjoint source identifiers across clients and splits.
All five runs use this same partition; variability across partitions is
not measured.

\subsection{Model and training choices}

The classifier is an MLP with widths $784,512,256,64,10$, biases, and ReLU
after each hidden layer. The classifier dimensions follow the FedRep
source code. We apply cross-entropy to logits.

FusedSpaceFed retains its private persistent encoder and shared decoder,
using the compact U-Net with base width 16 and $d_z=64$. The decoder has
a linear output, and fusion is $x+D(E_i(x))$, without clamping or extra
normalization. Each of 200 rounds samples 15 clients uniformly without
replacement. With batch size 10, a selected client performs one epoch
of encoder-only MSE warm-up, followed by five epochs of cross-entropy
training of encoder, decoder, and classifier. The latter phase has no
reconstruction loss. Decoder and classifier updates are averaged
uniformly across selected clients.

The selected classifier optimizer is SGD with learning rate 0.02,
momentum 0.5, weight decay $10^{-4}$ on weights and zero on biases.
Encoder and decoder use Adam with learning rate $3\times10^{-4}$,
$\beta=(0.9,0.999)$, $\epsilon=10^{-8}$, and no weight decay.
Active gradients are clipped to L2 norm 1.0 separately for each optimizer.
Optimizers restart at each client participation; Adam state persists
between the two local phases. Learning rates are constant. Computation
uses Float32 with AMP and TF32 disabled.

\subsection{Validation-based calibration}

Calibration uses only the original training portion. Within each
client--class group, $\lfloor n/5\rfloor$ examples are held out using a
deterministic hash ordering with seed 20261004, leaving 18,374 fit and
4,362 validation examples. Six configurations are specified in advance,
as triples (classifier learning rate, autoencoder learning rate, clipping
norm): $(0.01,0.001,1)$, $(0.01,0.0003,1)$, $(0.01,0.0001,1)$,
$(0.02,0.0003,1)$, $(0.005,0.0003,1)$, and $(0.01,0.0003,2)$.

All six are screened for 80 rounds with seed 141, using sample-weighted
validation accuracy averaged over rounds 71--80. The reference and the
two highest-scoring alternatives are extended to 200 rounds and also
run with seed 142. Selection uses the mean of the two seeds' validation
accuracies over rounds 191--200. The chosen triple $(0.02,0.0003,1)$
obtains $88.77\%$ on this selection criterion. It is frozen before the
five final runs, which start afresh with seeds 41--45 and use all 22,736
original training examples.

\subsection{Evaluation and results}

After each of rounds 191--200, all 150 clients are evaluated on their
original local test examples, using the current shared decoder and
classifier and their persistent private encoder, without test-time
adaptation. For seed $s$ and round $t$, let $c_{s,t,i}$ be the number of
correct predictions on client $i$ and $n_i$ its test-set size. Our primary
and secondary accuracies are, respectively,
\[
 A_{s,t}=100\frac{\sum_i c_{s,t,i}}{\sum_i n_i},
 \qquad
 U_{s,t}=\frac{100}{150}\sum_i\frac{c_{s,t,i}}{n_i}.
\]
We average ten rounds within each seed, then report the mean and sample
standard deviation ($n-1$ denominator) across five seed means.
All runs complete 200 rounds; no best seed, round, or checkpoint is selected.

The primary result is $79.05\pm2.68\%$; the uniform-client result is
$80.90\pm2.81\%$ (Table~\ref{tab:fedrep_reconstructed_seeds}).
Table~\ref{tab:fedrep_published_comparison} gives contextual references.
Our primary result is sample-weighted, while Collins et al. describe
an average of local accuracies~\cite{collins2021fedrep}.

The published methods include Fed-MTL \cite{smith2017fedmtl},
Per-FedAvg \cite{fallah2020perfedavg}, LG-FedAvg \cite{liang2020lgfed},
L2GD \cite{hanzely2020l2gd}, and APFL \cite{deng2020apfl}.

\begin{table}[t]
\begin{minipage}[t]{0.48\textwidth}
\centering
\caption{Accuracy (\%) by seed on our fixed reconstructed partition.
Each entry averages rounds 191--200. SD is across five seed means.}
\label{tab:fedrep_reconstructed_seeds}
\begin{tabular}{lrr}
\toprule
Seed & Sample-weighted & Uniform-client \\
\midrule
41 & 82.34 & 84.39 \\
42 & 75.26 & 77.77 \\
43 & 77.71 & 78.31 \\
44 & 80.21 & 82.47 \\
45 & 79.72 & 81.57 \\
\midrule
Mean & 79.05 & 80.90 \\
Sample SD & 2.68 & 2.81 \\
\bottomrule
\end{tabular}
\end{minipage}\hfill
\begin{minipage}[t]{0.48\textwidth}
\centering
\caption{Published FEMNIST values from Collins et al.~\cite{collins2021fedrep},
column $(150,3)$, and our separately measured result on the reconstructed
partition. +FT denotes 10 epochs of client-local SGD on the prediction head
after global training.}
\label{tab:fedrep_published_comparison}
\begin{tabular}{lr}
\toprule
Method & Accuracy (\%) \\
\midrule
\multicolumn{2}{l}{\textit{Published; uncertainty not reported}} \\
Local Only & 60.86 \\
FedAvg & 51.64 \\
FedAvg+FT & 72.41 \\
FedProx & 18.89 \\
FedProx+FT & 53.54 \\
SCAFFOLD & 17.65 \\
SCAFFOLD+FT & 52.11 \\
Fed-MTL & 54.11 \\
Per-FedAvg & 71.51 \\
LG-FedAvg & 62.08 \\
L2GD & 66.18 \\
APFL & 70.74 \\
Ditto & 68.28 \\
FedPer & 76.91 \\
FedRep & 78.56 \\
\midrule
\multicolumn{2}{l}{\textit{Ours; reconstructed partition, mean $\pm$ SD}} \\
FusedSpaceFed, calibrated & $79.05\pm2.68$ \\
\bottomrule
\end{tabular}
\end{minipage}
\end{table}
\section{Capacity- and Compute-Matched Comparison with FedAvg}
\label{app:capacity_compute_comparison}

\subsection{Digits setting and model}

We use the five-domain Digits benchmark associated with
Li et al.~\cite{li2021fedbn}: MNIST, SVHN, USPS, SynthDigits and MNIST-M.
Each domain is assigned to one client with 743 training images, giving
3,715 training images in total. The fixed training partition and the full
domain test sets are used for both methods. Images are represented as
three-channel $28\times28$ inputs, with pixel values normalized to
$[-1,1]$. All five clients participate in each of 300 communication rounds,
and shared states are aggregated uniformly.

The classifier has three convolutional layers with channel widths
$3,64,64,128$, followed by fully connected layers with widths
$6272,2048,512,10$. Its batch-normalization parameters and buffers are shared.
FusedSpaceFed uses a compact U-Net with base width 16 and bottleneck
width $d_z=64$, a persistent private encoder for each client, and a shared
decoder. Classification uses the fused input $x+D(E_i(x))$.

For FedAvg, the first fully connected layer is widened from 2048 to 2065
units; the following layer and the corresponding batch-normalization
layer are adjusted accordingly. The active parameter count per client is
14,336,285 for FusedSpaceFed, comprising 14,219,210 classifier parameters,
72,080 encoder parameters and 44,995 decoder parameters.
The enlarged FedAvg classifier has 14,334,589 parameters, a relative
difference of $0.01183\%$. FusedSpaceFed stores its five client encoders
separately, together with the shared decoder and classifier.

On Digits, the encoder and decoder together add $0.82\%$ of the
classifier parameter count, with $0.51\%$ from the private encoder.
These ratios describe parameters. Complete memory costs also include
activations, gradients, and optimizer state.

\subsection{Local optimization and FLOP budget}

Each FusedSpaceFed client performs one encoder-only reconstruction epoch
with the decoder frozen, followed by one classification epoch updating
the encoder, decoder and classifier. Reconstruction uses mean squared
error; classification uses cross-entropy. The maximum batch size is 32,
and the final batch of each epoch is retained.

The FedAvg local workload is set using the combined reconstruction and
classification FLOP budget of FusedSpaceFed for each client and round.
It comprises one pass through the local training set followed by additional
shuffled minibatches. Batch sizes are selected using integer arithmetic,
and the unspent remainder is carried to subsequent rounds.

Dense forward and backward operations are counted with Torch 2.5.1
\texttt{Flop\allowbreak Counter\allowbreak Mode}, assigning two FLOPs to a fused multiply-add.
The count includes gradient propagation through the frozen decoder during
reconstruction. Optimizer updates and gradient-norm clipping are accounted
for using $5P$ scalar operations per SGD step and $16P$ per Adam step,
where $P$ is the number of parameters updated by that optimizer.
Batch normalization, activations, pooling, loss evaluation, finite-value
checks, copies, aggregation and kernel overhead are outside this FLOP
accounting convention.

Table~\ref{tab:capacity_compute_resources} gives the cumulative counts
per final run. The relative difference in counted training FLOPs is
$0.000198\%$. Across all clients and rounds, FusedSpaceFed performs
36,000 reconstruction steps and 36,000 classification steps; FedAvg
performs 63,000 classification steps. The corresponding numbers of
supervised sample presentations are 1,114,500 and 1,956,535.

\begin{table}[H]
\centering
\small
\setlength{\tabcolsep}{4pt}
\caption{Active parameters per client and cumulative training FLOPs
per run. The FusedSpaceFed FLOP count includes reconstruction warm-up.}
\label{tab:capacity_compute_resources}
\begin{tabular}{lrr}
\toprule
Method & Parameters & FLOPs ($10^{12}$) \\
\midrule
FusedSpaceFed & 14,336,285 & 551.898005 \\
FedAvg, enlarged & 14,334,589 & 551.896914 \\
\bottomrule
\end{tabular}
\end{table}

\subsection{Validation-based calibration}

For each domain, 149 of the 743 training images are assigned to
validation and 594 to fitting, using deterministic class-stratified
selection with data seed 20261005. The same split is used by both
methods.

For FedAvg, nine configurations are evaluated for 60 rounds with
seed 142, combining classifier learning rates
$\{0.005,0.01,0.02\}$ and gradient-clipping norms $\{0.5,1,2\}$.
Selection uses the uniform mean of domain validation accuracies at
round 60 and yields classifier learning rate 0.02 and clipping norm 2.

FusedSpaceFed uses the validation-selected configuration described in
Appendix~\ref{app:feature_heterogeneity_digits}. Candidate configurations
are screened for 120 rounds and shortlisted configurations are confirmed
over 300 rounds using two validation seeds. The selected configuration
uses classifier learning rate 0.1, autoencoder learning rate
$3\times10^{-4}$, and clipping norm 10.

The two methods use the same validation split and different search
schedules. Both selected FedAvg hyperparameters lie at the upper end of
the evaluated grid. Matching counted FLOPs gives FedAvg more supervised
steps (42 versus 24 per client per round). The search budget and the
number of supervised updates should be considered when interpreting
the comparison.

The classifier optimizer is SGD with zero momentum and weight decay.
Encoder and decoder use Adam with $\beta=(0.9,0.999)$,
$\epsilon=10^{-8}$ and zero weight decay. Optimizers are initialized at
each client participation, with Adam state retained between the two
local phases. Learning rates are constant. Computation uses Float32
with AMP and TF32 disabled.

The selected configurations are fixed before the final runs.
Both methods are trained from scratch on all 743 training images per
client for 300 rounds, using paired seeds 42--46.

\subsection{Evaluation and results}

At round 300, each client is evaluated on its domain's full test set.
FusedSpaceFed predictions combine that client's encoder with the final
shared decoder and classifier; FedAvg uses its final shared classifier.
Evaluation uses inference mode and the parameters obtained from training.

Let $c_{s,d}$ and $n_d$ denote the correct-prediction count and test-set
size for seed $s$ and domain $d$, respectively. The uniform-domain
primary accuracy and the sample-weighted accuracy are, respectively,
\[
 U_s=\frac{100}{5}\sum_{d=1}^{5}\frac{c_{s,d}}{n_d},
 \qquad
 A_s=100\frac{\sum_{d=1}^{5}c_{s,d}}{\sum_{d=1}^{5}n_d}.
\]
We report means and sample standard deviations across the five paired
seeds, using the $n-1$ denominator. The uniform-domain accuracy is
$85.86\pm0.85\%$ for FusedSpaceFed and $82.06\pm0.22\%$ for FedAvg.
Table~\ref{tab:capacity_compute_seeds} reports the primary result and
paired differences. The sample-weighted result is $84.51\pm0.75\%$
for FusedSpaceFed and $79.68\pm0.39\%$ for FedAvg.
Table~\ref{tab:capacity_compute_domains} gives the domain-level results.

\begin{table}[H]
\centering
\small
\setlength{\tabcolsep}{4pt}
\caption{Final-round uniform-domain accuracy (\%) and paired difference
(FusedSpaceFed minus FedAvg, in percentage points).
Paired differences are computed before rounding the displayed accuracies.
Bold indicates the higher accuracy in each row.}
\label{tab:capacity_compute_seeds}
\begin{tabular}{lrrr}
\toprule
Seed & FusedSpaceFed & FedAvg & Difference \\
\midrule
42 & \textbf{84.67} & 82.27 & $+2.40$ \\
43 & \textbf{86.30} & 82.15 & $+4.15$ \\
44 & \textbf{85.32} & 82.25 & $+3.08$ \\
45 & \textbf{86.76} & 81.78 & $+4.98$ \\
46 & \textbf{86.26} & 81.89 & $+4.37$ \\
\midrule
Mean & \textbf{85.86} & 82.06 & $+3.80$ \\
Sample SD & 0.85 & 0.22 & 1.04 \\
\bottomrule
\end{tabular}
\end{table}

\begin{table}[H]
\centering
\small
\setlength{\tabcolsep}{4pt}
\caption{Final-round domain accuracy (\%): mean and sample standard
deviation across five seeds.
Bold indicates the higher mean accuracy in each row.}
\label{tab:capacity_compute_domains}
\begin{tabular}{lrr}
\toprule
Domain & FusedSpaceFed & FedAvg \\
\midrule
MNIST & $\boldsymbol{96.95\pm0.24}$ & $95.93\pm0.24$ \\
SVHN & $\boldsymbol{67.83\pm2.88}$ & $61.57\pm1.43$ \\
USPS & $\boldsymbol{96.67\pm0.28}$ & $95.94\pm0.25$ \\
SynthDigits & $\boldsymbol{86.32\pm0.50}$ & $81.31\pm0.54$ \\
MNIST-M & $\boldsymbol{81.55\pm0.77}$ & $75.58\pm0.64$ \\
\bottomrule
\end{tabular}
\end{table}

\section{Feature Heterogeneity on Digits}
\label{app:feature_heterogeneity_digits}

We use the data partition, preprocessing, and FusedSpaceFed architecture
described in Appendix~\ref{app:capacity_compute_comparison}. Each domain
contributes 743 training examples, with the class frequencies present in
the distributed partition. Images are represented as three-channel
$28\times28$ inputs normalized to $[-1,1]$. All five clients participate
in every round, with uniform aggregation of the shared decoder and
classifier. The classifier's batch-normalization parameters and running
statistics are included in its shared state.

Hyperparameter selection uses a fixed split of 594 training and 149
validation examples per client. Candidate configurations are screened for
120 rounds, followed by 300-round confirmation of shortlisted
configurations using two validation seeds. Selection is based on the mean
final-round validation accuracy across domains and confirmation seeds.
The selected configuration uses classifier SGD with learning rate 0.1,
encoder--decoder Adam with learning rate 0.0003, and gradient-norm clipping
at 10. Each communication round includes one encoder-only reconstruction
warm-up epoch followed by one end-to-end classification epoch, with batch
size 32.

The selected configuration is then trained from scratch on all 743
training examples per client using seeds 42--46. At round 300, each
client-conditioned predictor is evaluated on its domain's test set.
We report the mean and sample standard deviation across the five runs
for each domain in Table~\ref{tab:feature_heterogeneity_digits}.
The uniform mean across domains is computed within each run and then
summarized across runs.

The Digits benchmark primarily measures feature heterogeneity. FusedSpaceFed
has the highest reported uniform-domain mean, while FedBN
leads on SVHN and USPS (Table~\ref{tab:feature_heterogeneity_digits}).
The published baselines and FusedSpaceFed were evaluated in separate runs.

\begin{table}[htbp]
\centering
\small
\setlength{\tabcolsep}{9pt}
\caption{Test accuracy (\%) on the five-domain Digits benchmark.
Published domain-level means and standard deviations for FedAvg, FedProx,
and FedBN are from Table~11 of Li et al.~\cite{li2021fedbn}. FusedSpaceFed results
are means and sample standard deviations across five runs at round 300.
The published uniform-domain means are computed from the five domain-level
means. Bold marks the largest reported mean in each row.}
\label{tab:feature_heterogeneity_digits}
\begin{tabular}{lrrrr}
\toprule
Domain & \shortstack{FedAvg\\published} & \shortstack{FedProx\\published}
       & \shortstack{FedBN\\published} & \shortstack{FusedSpaceFed\\ours} \\
\midrule
MNIST       & $95.87\pm0.20$ & $95.75\pm0.21$ & $96.57\pm0.13$ & $\boldsymbol{96.95\pm0.24}$ \\
SVHN        & $62.86\pm1.49$ & $63.08\pm1.62$ & $\boldsymbol{71.04\pm0.31}$ & $67.83\pm2.88$ \\
USPS        & $95.56\pm0.27$ & $95.58\pm0.31$ & $\boldsymbol{96.97\pm0.32}$ & $96.67\pm0.28$ \\
SynthDigits & $82.27\pm0.44$ & $82.34\pm0.37$ & $83.19\pm0.42$ & $\boldsymbol{86.32\pm0.50}$ \\
MNIST-M     & $76.85\pm0.54$ & $76.64\pm0.55$ & $78.33\pm0.66$ & $\boldsymbol{81.55\pm0.77}$ \\
\midrule
Uniform mean & $82.68$ & $82.68$ & $85.22$ & $\boldsymbol{85.86\pm0.85}$ \\
\bottomrule
\end{tabular}
\end{table}
\FloatBarrier
\section{Component and Gradient Diagnostics on Digits}
\label{app:digits_diagnostics}

We use the five calibrated FusedSpaceFed runs (seeds 42--46) reported in
Sections~\ref{sec:feature_heterogeneity_digits} and \ref{sec:capacity_compute}.
The data partition, architecture, and validation-selected hyperparameters
are those in Appendices~\ref{app:capacity_compute_comparison} and
\ref{app:feature_heterogeneity_digits}. The full-model reference is therefore
the same $85.86\pm0.85\%$ uniform-domain accuracy reported in the main text.

\subsection{Decoder Behavior and Reconstruction Warm-Up}
\label{app:digits_decoder}

What role does reconstruction warm-up play before task-driven optimization?
We replay one local participation from copies of the initial and final
(round 300) checkpoints of the five full-model runs, using a fixed training
probe of 160 examples per domain, arranged in five batches of 32.
Each replay performs one encoder-only warm-up epoch followed by one
end-to-end classification epoch. Optimizers are reset at the start of
participation, as in the Digits training protocol, with continuous Adam
state between the two phases. Metrics are evaluated with frozen BatchNorm
statistics. The intermediate states are local diagnostic replays from the
saved checkpoints.

In these local replays from copied checkpoints, warm-up reduces
reconstruction MSE averaged across seeds in every domain and at both
checkpoint stages (Table~\ref{tab:digits_reconstruction}). Starting
from the final checkpoints, mean MSE across domains and seeds decreases
from 0.4512 to 0.4477 after warm-up, then increases to 0.5028 after
classification. The replay uses the stored encoders of participating
clients. Warm-up improves reconstruction in the replay, while the
subsequent task loss shapes the decoder output for classification.

\begin{table}[t]
\centering
\small
\setlength{\tabcolsep}{8pt}
\caption{Reconstruction MSE on the fixed Digits training probes, averaged over five seeds. Each checkpoint is copied before a local replay. Before, Warm-up, and Classification denote successive replay states; the two column groups start from initialization and round 300.}
\label{tab:digits_reconstruction}
\begin{adjustbox}{max width=\linewidth}
\begin{tabular}{lrrrrrr}
\toprule
& \multicolumn{3}{c}{Initial checkpoints} & \multicolumn{3}{c}{Final checkpoints} \\
\cmidrule(lr){2-4}\cmidrule(lr){5-7}
Domain & Before & Warm-up & Classification & Before & Warm-up & Classification \\
\midrule
MNIST & 0.9428 & 0.9213 & 0.9239 & 0.9023 & 0.8962 & 1.1163 \\
SVHN & 0.1965 & 0.1921 & 0.1924 & 0.1877 & 0.1853 & 0.1955 \\
USPS & 0.5946 & 0.5804 & 0.5813 & 0.5649 & 0.5611 & 0.5715 \\
SynthDigits & 0.3730 & 0.3656 & 0.3670 & 0.3517 & 0.3482 & 0.3668 \\
MNIST-M & 0.2845 & 0.2795 & 0.2772 & 0.2496 & 0.2475 & 0.2639 \\
\bottomrule
\end{tabular}
\end{adjustbox}
\end{table}

\begin{figure}[t]
\centering
\setlength{\tabcolsep}{5pt}
\begin{tabular}{rccccc}
 & MNIST & SVHN & USPS & SynthDigits & MNIST-M \\
\raisebox{.20in}{\scriptsize\shortstack[r]{Input}} & \includegraphics[width=.56in,trim=47.4bp 663.0bp 430.2bp 95.4bp,clip]{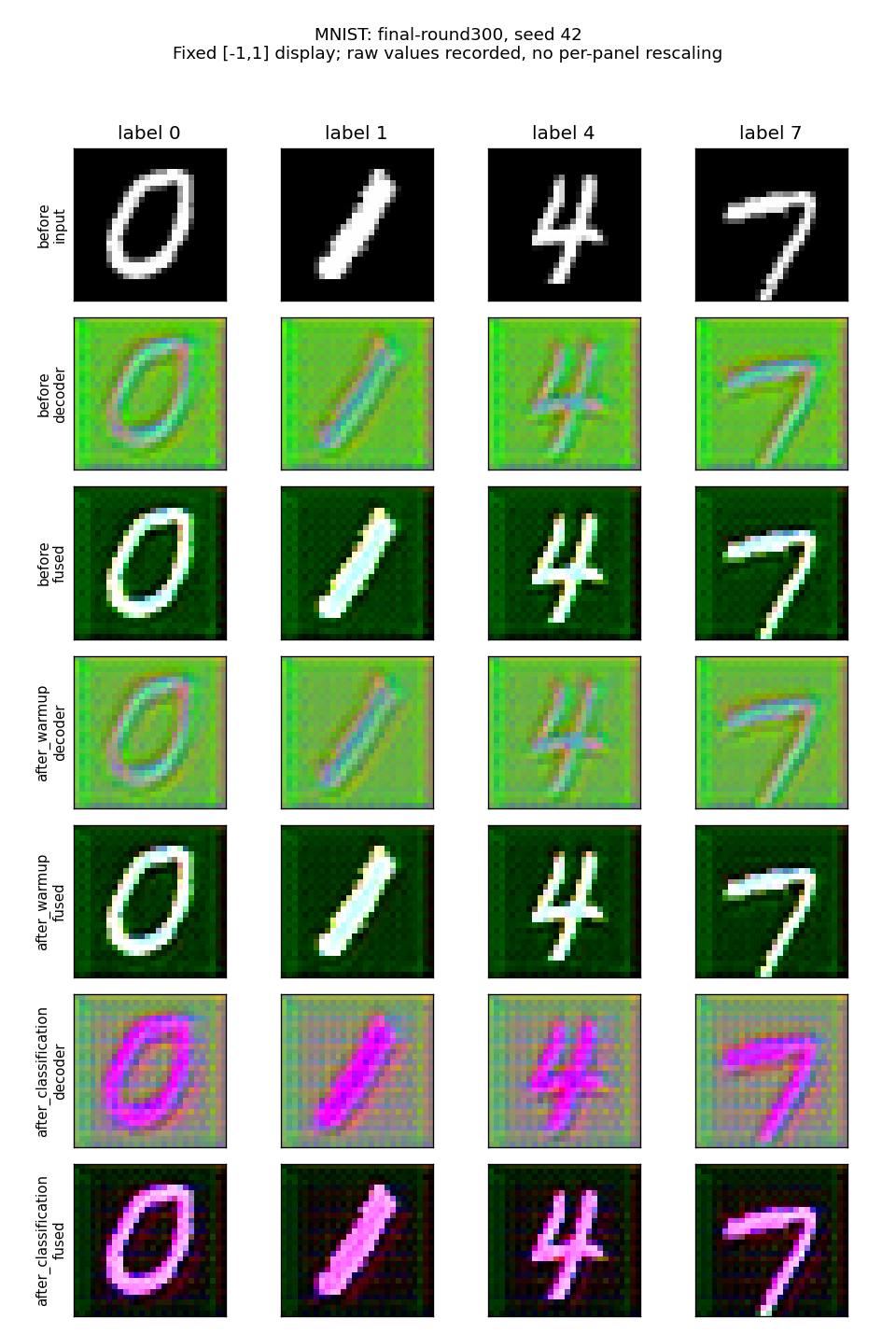} & \includegraphics[width=.56in,trim=47.4bp 663.0bp 430.2bp 95.4bp,clip]{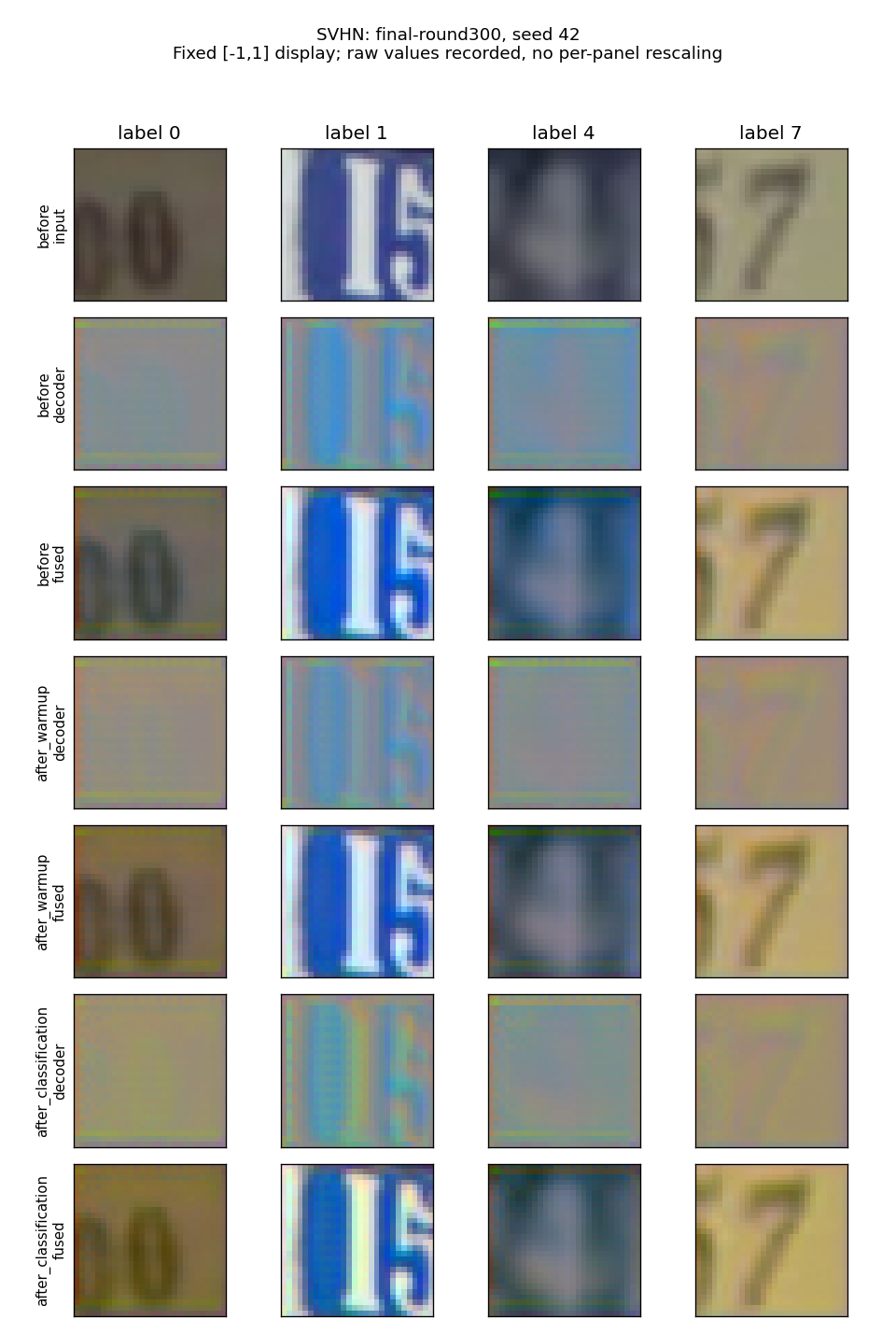} & \includegraphics[width=.56in,trim=47.4bp 663.0bp 430.2bp 95.4bp,clip]{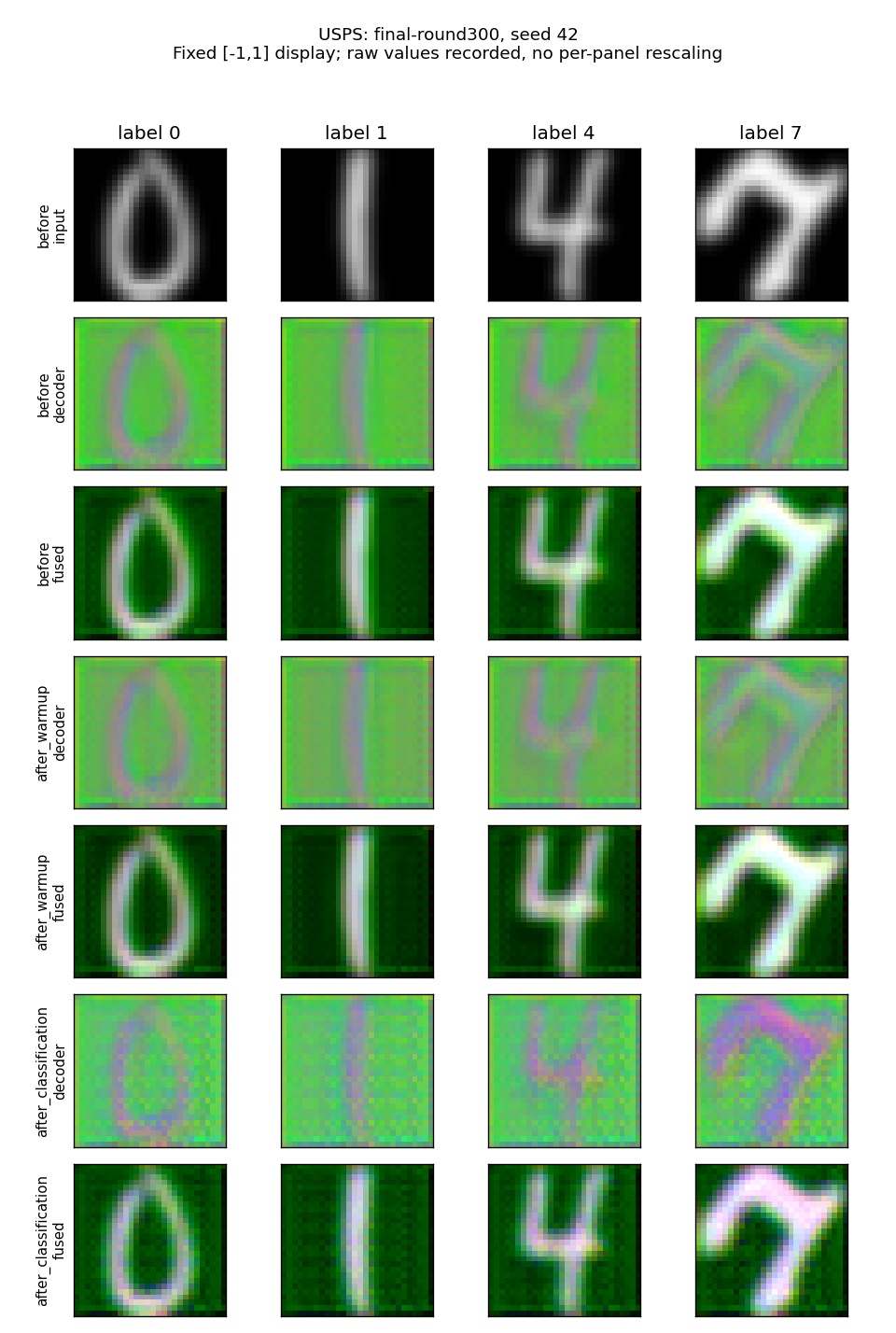} & \includegraphics[width=.56in,trim=47.4bp 663.0bp 430.2bp 95.4bp,clip]{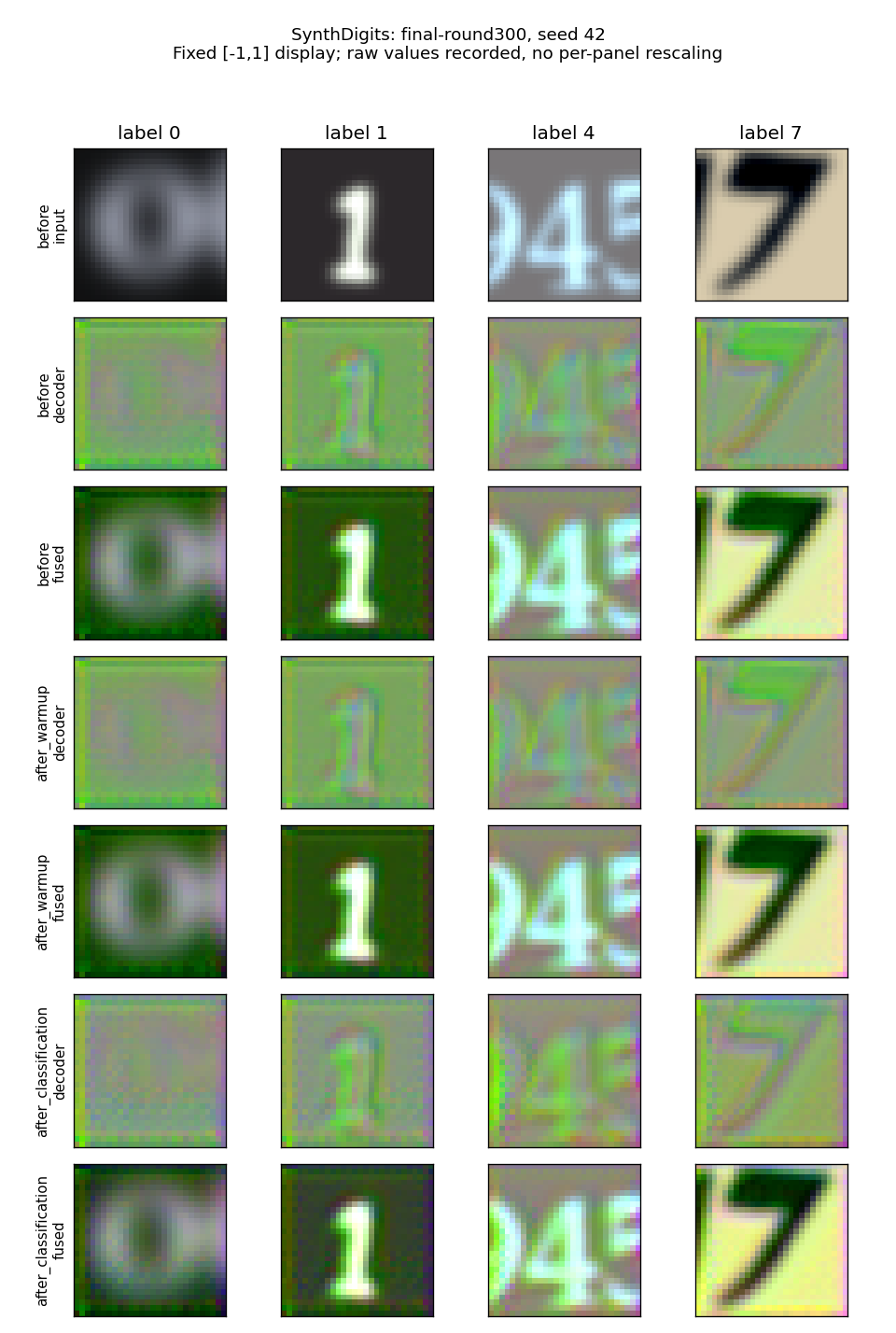} & \includegraphics[width=.56in,trim=47.4bp 663.0bp 430.2bp 95.4bp,clip]{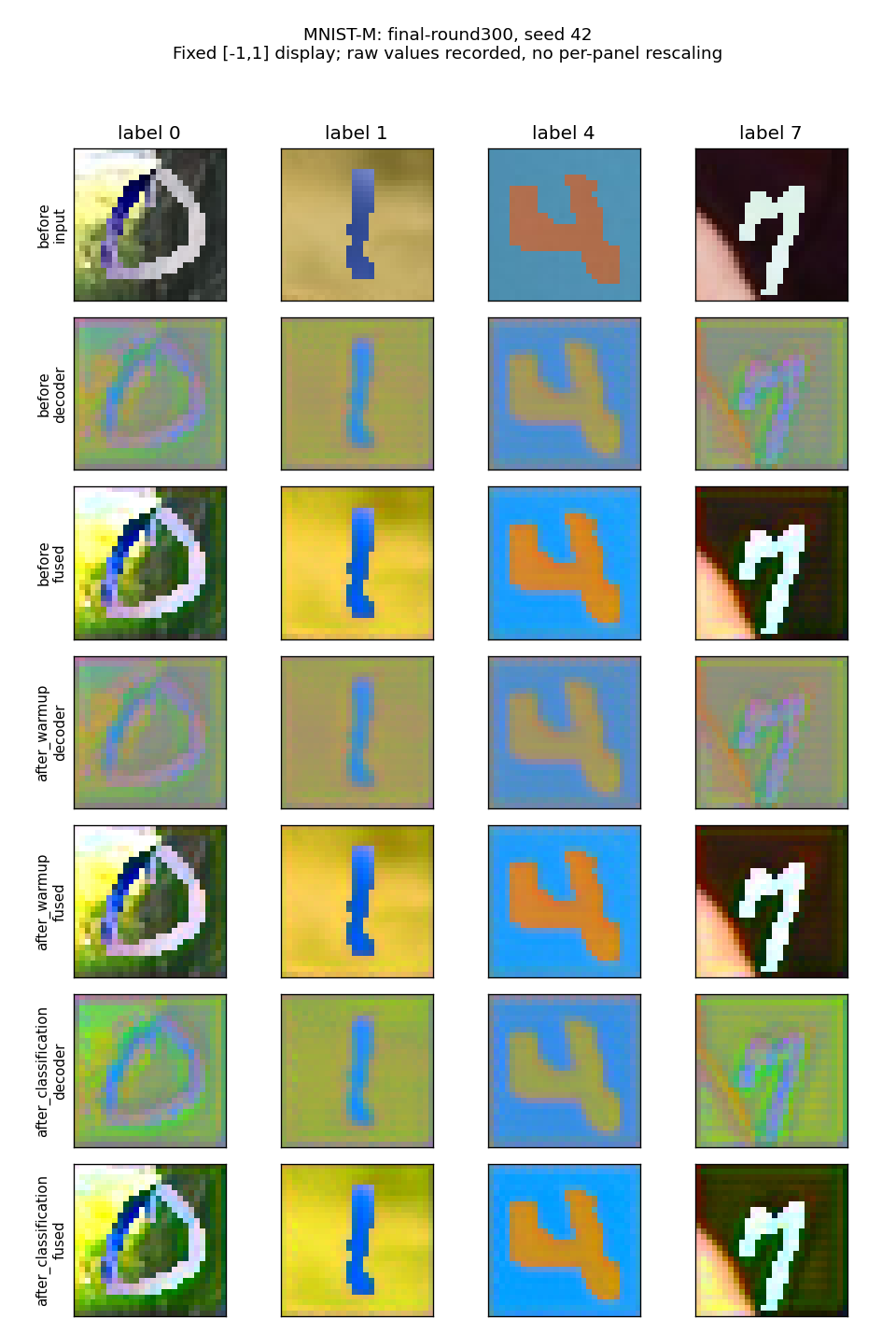} \\[-2pt]
\raisebox{.20in}{\scriptsize\shortstack[r]{Before\\decoder}} & \includegraphics[width=.56in,trim=47.4bp 554.4bp 430.2bp 204.0bp,clip]{figures/digits/final-round300-MNIST.png} & \includegraphics[width=.56in,trim=47.4bp 554.4bp 430.2bp 204.0bp,clip]{figures/digits/final-round300-SVHN.png} & \includegraphics[width=.56in,trim=47.4bp 554.4bp 430.2bp 204.0bp,clip]{figures/digits/final-round300-USPS.png} & \includegraphics[width=.56in,trim=47.4bp 554.4bp 430.2bp 204.0bp,clip]{figures/digits/final-round300-SynthDigits.png} & \includegraphics[width=.56in,trim=47.4bp 554.4bp 430.2bp 204.0bp,clip]{figures/digits/final-round300-MNIST-M.png} \\[-2pt]
\raisebox{.20in}{\scriptsize\shortstack[r]{Before\\fused}} & \includegraphics[width=.56in,trim=47.4bp 445.2bp 430.2bp 313.2bp,clip]{figures/digits/final-round300-MNIST.png} & \includegraphics[width=.56in,trim=47.4bp 445.2bp 430.2bp 313.2bp,clip]{figures/digits/final-round300-SVHN.png} & \includegraphics[width=.56in,trim=47.4bp 445.2bp 430.2bp 313.2bp,clip]{figures/digits/final-round300-USPS.png} & \includegraphics[width=.56in,trim=47.4bp 445.2bp 430.2bp 313.2bp,clip]{figures/digits/final-round300-SynthDigits.png} & \includegraphics[width=.56in,trim=47.4bp 445.2bp 430.2bp 313.2bp,clip]{figures/digits/final-round300-MNIST-M.png} \\[-2pt]
\raisebox{.20in}{\scriptsize\shortstack[r]{After warm-up\\decoder}} & \includegraphics[width=.56in,trim=47.4bp 336.0bp 430.2bp 422.4bp,clip]{figures/digits/final-round300-MNIST.png} & \includegraphics[width=.56in,trim=47.4bp 336.0bp 430.2bp 422.4bp,clip]{figures/digits/final-round300-SVHN.png} & \includegraphics[width=.56in,trim=47.4bp 336.0bp 430.2bp 422.4bp,clip]{figures/digits/final-round300-USPS.png} & \includegraphics[width=.56in,trim=47.4bp 336.0bp 430.2bp 422.4bp,clip]{figures/digits/final-round300-SynthDigits.png} & \includegraphics[width=.56in,trim=47.4bp 336.0bp 430.2bp 422.4bp,clip]{figures/digits/final-round300-MNIST-M.png} \\[-2pt]
\raisebox{.20in}{\scriptsize\shortstack[r]{After warm-up\\fused}} & \includegraphics[width=.56in,trim=47.4bp 227.4bp 430.2bp 531.0bp,clip]{figures/digits/final-round300-MNIST.png} & \includegraphics[width=.56in,trim=47.4bp 227.4bp 430.2bp 531.0bp,clip]{figures/digits/final-round300-SVHN.png} & \includegraphics[width=.56in,trim=47.4bp 227.4bp 430.2bp 531.0bp,clip]{figures/digits/final-round300-USPS.png} & \includegraphics[width=.56in,trim=47.4bp 227.4bp 430.2bp 531.0bp,clip]{figures/digits/final-round300-SynthDigits.png} & \includegraphics[width=.56in,trim=47.4bp 227.4bp 430.2bp 531.0bp,clip]{figures/digits/final-round300-MNIST-M.png} \\[-2pt]
\raisebox{.20in}{\scriptsize\shortstack[r]{After classification\\decoder}} & \includegraphics[width=.56in,trim=47.4bp 118.8bp 430.2bp 639.6bp,clip]{figures/digits/final-round300-MNIST.png} & \includegraphics[width=.56in,trim=47.4bp 118.8bp 430.2bp 639.6bp,clip]{figures/digits/final-round300-SVHN.png} & \includegraphics[width=.56in,trim=47.4bp 118.8bp 430.2bp 639.6bp,clip]{figures/digits/final-round300-USPS.png} & \includegraphics[width=.56in,trim=47.4bp 118.8bp 430.2bp 639.6bp,clip]{figures/digits/final-round300-SynthDigits.png} & \includegraphics[width=.56in,trim=47.4bp 118.8bp 430.2bp 639.6bp,clip]{figures/digits/final-round300-MNIST-M.png} \\[-2pt]
\raisebox{.20in}{\scriptsize\shortstack[r]{After classification\\fused}} & \includegraphics[width=.56in,trim=47.4bp 9.6bp 430.2bp 748.8bp,clip]{figures/digits/final-round300-MNIST.png} & \includegraphics[width=.56in,trim=47.4bp 9.6bp 430.2bp 748.8bp,clip]{figures/digits/final-round300-SVHN.png} & \includegraphics[width=.56in,trim=47.4bp 9.6bp 430.2bp 748.8bp,clip]{figures/digits/final-round300-USPS.png} & \includegraphics[width=.56in,trim=47.4bp 9.6bp 430.2bp 748.8bp,clip]{figures/digits/final-round300-SynthDigits.png} & \includegraphics[width=.56in,trim=47.4bp 9.6bp 430.2bp 748.8bp,clip]{figures/digits/final-round300-MNIST-M.png} \\[-2pt]
\end{tabular}
\caption{Digits decoder probes from the final checkpoint, seed 42. Each column uses the first preselected class-0 example in that domain; the same example is shown throughout its local replay. Rows show the input and the decoder and fused outputs before adaptation, after warm-up, and after classification. All panels retain the fixed display range $[-1,1]$ of the archived grids; clipping is applied only for visualization, without panel-specific rescaling. Quantitative measurements use the raw, unclipped outputs.}
\label{fig:digits_decoder_probe}
\end{figure}

The decoder ends with a linear convolution, allowing output values beyond
the normalized input range $[-1,1]$. Figure~\ref{fig:digits_decoder_probe}
illustrates the image-space signals before and after each phase.
All measured outputs, losses, and model states remain finite in these
replays. During warm-up, only the encoder changes; classification updates
the encoder, decoder, and classifier.

\subsection{Component Ablations}
\label{app:digits_ablation}

How do the design choices affect the accuracy of the complete fusion
pipeline? We reuse the five full-model runs and train each of three variants
from scratch with the same five seeds, giving 15 additional runs of
300 rounds. The variants remove reconstruction warm-up, share the encoder,
or remove the original-input pathway. In the shared-encoder variant, all
clients start with the same encoder and uniformly average its state together
with the decoder and classifier after each round. The decoder-only variant
classifies $D(E_i(x))$ while retaining private encoders and warm-up.

All variants inherit the hyperparameters selected for the full pipeline,
without additional tuning: classifier SGD with learning rate 0.1,
encoder--decoder Adam with learning rate 0.0003, clipping at 10, batch size
32, and $d_z=64$. Training uses all 743 examples per domain and one
classification epoch per round; the full, shared-encoder, and decoder-only
variants additionally perform one warm-up epoch. Each final model is
evaluated once on the five domain test sets, containing 147,509 examples
in total. Uniform-domain accuracy is computed within each run.

\begin{table}[t]
\centering
\small
\setlength{\tabcolsep}{15pt}
\caption{Digits component ablations. Uniform-domain test accuracy at round 300 and paired differences are mean $\pm$ sample standard deviation over seeds 42--46. Positive differences favor the full pipeline. Bold marks the highest mean accuracy among the evaluated variants.}
\label{tab:digits_ablation}
\begin{tabular}{lcc}
\toprule
Variant & Uniform-domain accuracy (\%) & Full $-$ variant (pp) \\
\midrule
Full FusedSpaceFed & $85.86\pm0.85$ & -- \\
Without warm-up & $85.71\pm0.79$ & $+0.15\pm0.53$ \\
Shared encoder & $\boldsymbol{86.18\pm0.47}$ & $-0.32\pm0.58$ \\
Decoder output only & $84.86\pm0.58$ & $+1.00\pm1.22$ \\
\bottomrule
\end{tabular}
\end{table}

Results are reported as mean $\pm$ sample standard deviation across five
paired seeds; differences are computed within each seed.
Removing warm-up also reduces the optimization budget and changes the Adam
state and minibatch order at the start of classification. This intervention
therefore measures the overall effect of removing the warm-up phase.

The full model scores $85.86\%$ on average, compared with $84.86\%$
using only the decoder output. The paired difference is
$+1.00\pm1.22$ percentage points. The no-warm-up model scores $85.71\%$
and the shared-encoder model scores $86.18\%$. The full-minus-variant
differences are $+0.15\pm0.53$ and $-0.32\pm0.58$ points, respectively.
The mean gain from warm-up is small relative to its seed variation.

\subsection{Fixed-State Gradient Dispersion}
\label{app:digits_gradients}

Can the learned fusion pathway realize the variance--covariance reduction
condition in Corollary~\ref{cor:fixed_round_reduction}? We compare original and fused
inputs at the initial and final checkpoints using identical classifier,
decoder, and private-encoder parameters. We use the same fixed training
probes as in Appendix~\ref{app:digits_decoder}, with no optimizer steps or
adaptation. For each client, we average the gradients of five minibatch
losses before computing cross-client dispersion.

The primary measurement freezes BatchNorm running statistics. A second
measurement uses batch statistics and restores all buffers before and after
each input pathway. These batch-statistic measurements condition the loss
on the fixed minibatches. Gradients are computed in float32 and accumulated
in float64. Table~\ref{tab:digits_gradient_decomposition} reports the terms
of the decomposition, which satisfy the identity to numerical precision.

\begin{table}[t]
\centering
\small
\setlength{\tabcolsep}{4pt}
\caption{Fixed-state classifier-gradient decomposition on Digits. Terms $\Gamma^{\mathrm{orig}}$, $\Gamma^{\mathrm{fused}}$, $B$, and $\Phi$ are means across five seeds. The ratio is computed within each seed and reported as mean $\pm$ sample standard deviation. The last column counts seeds satisfying $B+\Phi<0$. Frozen and Batch denote the two BatchNorm modes.}
\label{tab:digits_gradient_decomposition}
\begin{adjustbox}{max width=\linewidth}
\begin{tabular}{llrrrrcc}
\toprule
Stage & BN & $\Gamma^{\mathrm{orig}}$ & $\Gamma^{\mathrm{fused}}$ & $B$ & $\Phi$ & $\Gamma^{\mathrm{fused}}/\Gamma^{\mathrm{orig}}$ & Reduced \\
\midrule
Initial & Frozen & $2.001\times10^{-2}$ & $2.012\times10^{-2}$ & $1.054\times10^{-3}$ & $-9.383\times10^{-4}$ & $1.006\pm0.013$ & 2/5 \\
Initial & Batch & $78.6571$ & $78.5144$ & $10.5506$ & $-10.6934$ & $0.998\pm0.004$ & 3/5 \\
Final & Frozen & $13.8595$ & $10.6770$ & $1.2951$ & $-4.4775$ & $0.792\pm0.253$ & 4/5 \\
Final & Batch & $6.732\times10^{-2}$ & $1.580\times10^{-3}$ & $5.700\times10^{-2}$ & $-0.1227$ & $0.148\pm0.141$ & 5/5 \\
\bottomrule
\end{tabular}
\end{adjustbox}

\par\vspace{10pt}
\centering
\small
\setlength{\tabcolsep}{13pt}
\caption{Normalized and directional Digits gradient diagnostics, averaged across five seeds. Normalized dispersion is $\Gamma/(K^{-1}\sum_i\|g_i\|_2^2)$; cosine similarity is averaged over distinct pairs of client gradients. Orig.\ and Fused use identical model parameters and fixed training probes.}
\label{tab:digits_gradient_normalized}
\begin{tabular}{llrrrr}
\toprule
& & \multicolumn{2}{c}{Normalized dispersion} & \multicolumn{2}{c}{Pairwise cosine} \\
\cmidrule(lr){3-4}\cmidrule(lr){5-6}
Stage & BN & Orig. & Fused & Orig. & Fused \\
\midrule
Initial & Frozen & 0.7989 & 0.7988 & $-0.0048$ & $-0.0049$ \\
Initial & Batch & 0.7364 & 0.7370 & 0.0775 & 0.0763 \\
Final & Frozen & 0.7942 & 0.7996 & 0.0906 & 0.0440 \\
Final & Batch & 0.7966 & 0.7890 & 0.0218 & 0.0235 \\
\bottomrule
\end{tabular}
\end{table}

At the final checkpoints, the mean per-seed ratio
$\Gamma^{\mathrm{fused}}/\Gamma^{\mathrm{orig}}$ is $0.792\pm0.253$
with frozen BatchNorm statistics and $0.148\pm0.141$ with batch statistics.
The reduction condition holds in four of five seeds and all five seeds,
respectively. These trained fusion pathways therefore provide empirical
instances of the absolute-dispersion reduction identified by the analysis.

To distinguish absolute dispersion from gradient scale and direction,
let $Q_t=m_t^{-1}\sum_{i\in\mathcal{S}_t}\|g_{i,t}\|_2^2$. When $Q_t>0$,
normalized dispersion is $\widetilde{\Gamma}_t=\Gamma_t/Q_t
=1-\|\bar g_t\|_2^2/Q_t$. For mutually orthogonal gradients this quantity
equals $1-1/m_t$. Pairwise cosine similarity separately measures
directional agreement (Table~\ref{tab:digits_gradient_normalized}).

With frozen BatchNorm statistics, normalized dispersion increases
from 0.7942 to 0.7996 and mean pairwise cosine decreases from 0.0906
to 0.0440. With batch statistics, these quantities move from
0.7966 to 0.7890 and from 0.0218 to 0.0235, respectively. The
directions therefore show no consistent gain in agreement. The
reduction in absolute dispersion is primarily associated with lower
gradient magnitudes. A uniform positive rescaling of gradients
changes absolute dispersion quadratically while leaving both
normalized dispersion and pairwise cosine unchanged.
Both input pathways are evaluated at the same FusedSpaceFed state, whose
classifier was trained on fused inputs. Thus, the original-input pathway
is a fixed-state counterfactual; the cross-method measurements in
Section~\ref{sec:experiments} instead use each method's own final state.
\subsection{Controlled Study of Label Skew}
\label{app:controlled_label_skew}

We use the 1,797 scikit-learn digits images~\cite{pedregosa2011scikit}.
The source images are $8\times 8$, and the experiment uses
$16\times 16$ inputs. Each of five clients observes one fixed
acquisition transformation: identity, intensity inversion, reduced
contrast with noise, blur with an intensity offset, or a
$20^\circ$ rotation with translation. We vary the Dirichlet label
concentration between $\alpha=0.1$ and $\alpha=0.5$ and include a
balanced-label split. The runs last 100 communication rounds.
The complete pipeline is evaluated with three seeds, and the
component ablations use two paired seeds.

Table~\ref{tab:controlled_skew_dynamics} compares the original and
fused classifier gradients at the same FusedSpaceFed checkpoint.
At round 10, the dispersion reduction condition holds in at most one
seed per setting. By round 100 it holds in two seeds at $\alpha=0.1$
and in all three seeds for the other two settings. This comparison
captures how the fixed-state diagnostic changes with training.

\begin{table}[t]
\centering
\caption{Controlled digits: fixed-state classifier-gradient dispersion
ratios $\Gamma^{\mathrm{fused}}/\Gamma^{\mathrm{orig}}$ and numbers of
seeds exhibiting a reduction, at rounds 10 and 100.}
\label{tab:controlled_skew_dynamics}
\small
\begin{adjustbox}{max width=\linewidth}
\begin{tabular}{lrrrr}
\toprule
& \multicolumn{2}{c}{Round 10} & \multicolumn{2}{c}{Round 100} \\
\cmidrule(lr){2-3}\cmidrule(lr){4-5}
Label split & Ratio & Reduced & Ratio & Reduced \\
\midrule
$\alpha=0.1$ & 2.45 & 0/3 & 0.64 & 2/3 \\
$\alpha=0.5$ & 0.99 & 1/3 & 0.20 & 3/3 \\
Balanced & 1.80 & 0/3 & 0.48 & 3/3 \\
\bottomrule
\end{tabular}
\end{adjustbox}
\end{table}

Table~\ref{tab:controlled_skew_magnitude} compares each method at
its own checkpoints over rounds 50--100. FusedSpaceFed has lower
absolute dispersion in all three settings. Its normalized dispersion
is close to that of FedAvg within each setting, and the reported
mean pairwise cosines lie between $-0.06$ and $0$ for both methods.
Together, the diagnostics support a difference in gradient scale.
They do not show a consistent improvement in directional agreement.

\begin{table}[t]
\centering
\caption{Controlled digits: absolute and normalized classifier-gradient
dispersion over rounds 50--100, evaluated at each method's own
checkpoints.}
\label{tab:controlled_skew_magnitude}
\small
\begin{adjustbox}{max width=\linewidth}
\begin{tabular}{lrrrr}
\toprule
& \multicolumn{2}{c}{$\Gamma$} & \multicolumn{2}{c}{$\widetilde{\Gamma}$} \\
\cmidrule(lr){2-3}\cmidrule(lr){4-5}
Label split & FusedSpaceFed & FedAvg & FusedSpaceFed & FedAvg \\
\midrule
$\alpha=0.1$ & 519 & 1007 & 0.80 & 0.80 \\
$\alpha=0.5$ & 191 & 300 & 0.86 & 0.85 \\
Balanced & 227 & 307 & 0.86 & 0.87 \\
\bottomrule
\end{tabular}
\end{adjustbox}
\end{table}

Table~\ref{tab:controlled_skew_ablation} reports final accuracy
differences from paired runs. The mean advantage of the full
pipeline is larger at $\alpha=0.1$ than at $\alpha=0.5$ for all
three ablations. The warm-up comparison at $\alpha=0.1$ favors
the full pipeline by approximately 28.6 and 9.3 percentage points
in the two individual seeds. Under balanced labels, the
shared-encoder and full variants are within 1.6 points of one
another. These results characterize the tested synthetic setting.

\begin{table}[t]
\centering
\caption{Controlled digits: difference in final accuracy between the full
pipeline and each variant, in percentage points over two paired seeds.}
\label{tab:controlled_skew_ablation}
\small
\begin{tabular}{lrr}
\toprule
Variant & $\alpha=0.1$ & $\alpha=0.5$ \\
\midrule
Shared encoder & $+4.7$ & $+2.1$ \\
Without warm-up & $+18.9$ & $+2.3$ \\
Decoder output only & $+6.4$ & $+3.4$ \\
\bottomrule
\end{tabular}
\end{table}

\FloatBarrier
\section{Reference Implementation and Configuration}
\label{app:repro_details}

\subsection{Network architecture}

Table~\ref{tab:ae_layers} specifies the compact U-Net of the reference
implementation. It records convolution blocks in execution order.
Each two-convolution block uses bias-enabled $3\times3$ convolutions
with unit stride and padding 1, each followed by ReLU. Downsampling
uses $2\times2$ max pooling with stride 2. Upsampling uses biased
$2\times2$ transposed convolutions with stride 2 and zero padding.
The upsampled tensor is concatenated along channels with its
same-resolution skip tensor. The final biased $1\times1$
convolution uses unit stride, zero padding, and a linear output.
The encoder and decoder in this implementation contain no BatchNorm.

\begin{table}[htbp]
\centering
\caption{Reference autoencoder layout. Spatial sizes are given relative
to the input height and width. Two-convolution blocks include ReLU
after each convolution.}
\label{tab:ae_layers}
\small
\begin{tabular}{llll}
\toprule
Block & Operation & Channels & Spatial scale \\
\midrule
Encoder 1 & Two convolutions & $c_{\rm in}\to16\to16$ & $1$ \\
Encoder 2 & Max pool, two convolutions & $16\to32\to32$ & $1/2$ \\
Bottleneck & Max pool, two convolutions & $32\to d_z\to d_z$ & $1/4$ \\
Up 2 & Transposed convolution & $d_z\to32$ & $1/2$ \\
Decoder 2 & Concatenate and convolve twice & $64\to32\to32$ & $1/2$ \\
Up 1 & Transposed convolution & $32\to16$ & $1$ \\
Decoder 1 & Concatenate and convolve twice & $32\to16\to16$ & $1$ \\
Output & Linear convolution & $16\to c_{\rm in}$ & $1$ \\
\bottomrule
\end{tabular}
\end{table}

The medical and writer-level classifier uses an initial
$3\times3$ convolution with 16 filters and three pre-activation
residual stages of width 16, 32, and 64, each containing three
blocks. The first block in each of the last two stages uses stride 2.
Batch normalization and ReLU precede global average pooling and the
linear output layer. The trainable classifier count is
\[
 P_C=271{,}200+144c_{\rm in}+65c_{\rm out}.
\]
The shared classifier state contains $S_C=P_C+1{,}395$ scalars,
including BatchNorm running statistics and counters. Its serialized
size depends on the state dtypes. The compact decoder has no
additional buffers, so $S_D=P_D$. Table~\ref{tab:ae_parameters}
gives the encoder and decoder counts by bottleneck width and input
channels. The counts for $d_z=64$ and three input channels agree
with the autoencoder counts reported for Digits in
Appendix~\ref{app:capacity_compute_comparison}, whose classifier is
different.

\begin{table}[htbp]
\centering
\caption{Trainable parameter counts for the compact encoder and decoder
at the MedMNIST bottleneck widths.}
\label{tab:ae_parameters}
\small
\begin{tabular}{rrrrr}
\toprule
& \multicolumn{2}{c}{Grayscale ($c_{\rm in}=1$)}
& \multicolumn{2}{c}{RGB ($c_{\rm in}=3$)} \\
\cmidrule(lr){2-3}\cmidrule(lr){4-5}
$d_z$ & $P_E$ & $P_D$ & $P_E$ & $P_D$ \\
\midrule
8  & 19,264 & 37,793 & 19,552 & 37,827 \\
16 & 23,312 & 38,817 & 23,600 & 38,851 \\
32 & 34,864 & 40,865 & 35,152 & 40,899 \\
64 & 71,792 & 44,961 & 72,080 & 44,995 \\
\bottomrule
\end{tabular}
\end{table}

\subsection{Partitioning, evaluation and runtime}

The reference implementation uses per-class Dirichlet proportions
followed by multinomial allocation. It redraws the partition until
every medical client has training examples. The two-class partition
instead uses the cyclic assignment in Section~\ref{sec:experiments}.
Audits check that every training index is accounted for once. In
writer-level FEMNIST, the test split retains its original writer
identities. The component ablations and calibration of the
five-domain Digits benchmark use the separate settings in
Appendices~\ref{app:capacity_compute_comparison}
and~\ref{app:digits_diagnostics}.

The medical and writer-level training scripts use PyTorch,
torchvision, NumPy and scikit-learn. The reference scripts store
the configuration, partition information, run-level metrics and
software and device information in their output records. Terminal
classifier probes use evaluation-mode statistics in those
implementations. The frozen-statistics and batch-statistics
variants of the separate Digits probe are described in
Appendix~\ref{app:digits_gradients}.

\end{document}